\documentclass[lettersize,journal]{IEEEtran}
\usepackage{amsmath,amsfonts}
\usepackage{algorithmic}
\usepackage{algorithm}
\usepackage{array}
\usepackage[caption=false,font=normalsize,labelfont=sf,textfont=sf]{subfig}
\usepackage{textcomp}
\usepackage{stfloats}
\usepackage{comment}
\usepackage{url}
\usepackage[table]{xcolor}
\usepackage{verbatim}
\usepackage{graphicx}
\usepackage{newtxmath} 
\usepackage{multirow}
\usepackage{tabularx}
\usepackage{booktabs}
\usepackage{cite}
\definecolor{statsblue}{HTML}{7088A3}
\begin{document}

\title{XGC-AVQA: A Mixed-Source Benchmark and Semantic-Prior-Based Modeling for No-Reference Audio-Visual Quality Assessment}

\author{Chenyang Zhang~\IEEEmembership{Student Member,~IEEE}, Kaixuan Tian, Yiping Duan,~\IEEEmembership{Senior Member,~IEEE},\\
Xiaoming Tao,~\IEEEmembership{Fellow,~IEEE}, and Chang Wen Chen,~\IEEEmembership{Life Fellow,~IEEE}

\thanks{Yiping Duan is the corresponding author. This work was supported in part by the National Natural Science Foundation of China  (Nos. NSFC 62322109, 62531012, 62595731, 62595733, 62595735, 62227801, and U22B2001); in part by the Xplorer Prize in Information and Electronics technologies, and the Program of Jiangsu Province under Grant NTACT-2024-Z-001.

Chenyang Zhang, Kaixuan Tian, Yiping Duan, and Xiaoming Tao are with the Department of Electronic Engineering, Tsinghua University, and Beijing National Research Center for Information Science and Technology (BNRist), and the State Key Laboratory of Space Network and Communications, Beijing, 100084, China. Xiaoming Tao is also with the School of Computer Science and Technology, Xinjiang University, Xinjiang, 830046, China. Chang Wen Chen is with the Department of Computing, The Hong
Kong Polytechnic University, Hong Kong, China.
Emails: z-cy21@mails.tsinghua.edu.cn; tkx23@mails.tsinghua.edu.cn; yipingduan@mail.tsinghua.edu.cn; taoxm@mail.tsinghua.edu.cn;
changwen.chen@polyu.edu.hk}
}



\maketitle

\begin{abstract}
With the rapid growth of online multimedia platforms and immersive media applications, Audio-Visual Quality Assessment (AVQA) has become increasingly important for optimizing user Quality of Experience (QoE). However, existing AVQA datasets are limited in content diversity and source coverage, while current AVQA methods often rely on pixel-based visual features with insufficient semantic representations. To address these limitations, we introduce XGC-AVQA, to our knowledge the first mixed-source AVQA dataset spanning Professionally Generated Content (PGC), User-Generated Content (UGC), and AI-Generated Content (AIGC). XGC-AVQA contains 85 source sequences and 1,020 distorted samples with audio, video, and overall quality annotation. We also establish systematic benchmarks using handcrafted and deep learning methods. Furthermore, we propose XGCAVNet, a semantic-prior-based AVQA model built upon pretrained CLIP and CLAP encoders. A lightweight perceptual residual calibration module supplements the pretrained semantic features with distortion-sensitive cues, while a two-stage optimization strategy learns stable quality mappings without updating the pretrained encoders. Experiments on XGC-AVQA and two existing AVQA datasets demonstrate state-of-the-art performance and strong cross-dataset generalization. The dataset and code will be made publicly available at: https://github.com/Handvery/XGC-AVQA
\end{abstract}

\begin{IEEEkeywords}
Multi-source Dataset, Quality of Experience (QoE), Audio-Visual Quality Assessment (AVQA), Multi-modal Fusion.
\end{IEEEkeywords}

\section{Introduction}
\IEEEPARstart{W}{ith} the rapid growth of Internet services, mobile devices, and streaming platforms, multimedia content has become a dominant medium for information sharing and user interaction. As users are increasingly exposed to online videos, live streaming, social media, and immersive applications, perceptual quality assessment has become essential for improving user Quality of Experience (QoE)\cite{qoe2,qoe4,qoe5,qoe6}. As a key branch of QoE research, Video Quality Assessment (VQA) has been extensively studied over the past decade\cite{vqa1,vqa2,vqa3,vqa4,vqa5,vqa6}, achieving substantial progress in distortion analysis and subjective quality prediction.

However, real-world multimedia experience is rarely determined by the visual modality alone. Most practical multimedia content contains both visual and auditory information, where visual artifacts, audio distortions, background noise, and audio-visual inconsistency can jointly influence perceived quality. Therefore, conventional VQA methods that focus only on visual perception are insufficient for comprehensively modeling user experience, which has motivated growing research interest in Audio-Visual Quality Assessment (AVQA).

Although several AVQA datasets and methods have recently been proposed\cite{avqa1,avqa2,avqa3}, existing datasets still exhibit notable limitations. Many of them either lack clearly defined content sources or mainly focus on a single source type, such as User-Generated Content (UGC)\cite{livesjtu,sjtuuav}, resulting in limited content diversity. In addition, most existing AVQA datasets lack Professionally Generated Content (PGC), whose distortion characteristics and perceptual properties differ significantly due to professional production and post-processing pipelines. Moreover, with the rapid development of generative artificial intelligence, AI-Generated Content (AIGC) has become increasingly integrated into modern multimedia ecosystems\cite{agavqa}. In practical scenarios, PGC, UGC, and AIGC often coexist, introducing more complex semantic structures, distortion patterns, and perceptual characteristics. However, current AVQA datasets still lack comprehensive coverage of such mixed-source multimedia content, limiting the robustness and generalization ability of existing AVQA models.

Under these complex scenarios, semantic understanding becomes increasingly important for perceptual quality modeling. Unlike traditional visual distortions, AIGC-related degradations are often associated with high-level semantic distortions, such as unnatural motions and implausible content. Nevertheless, many existing AVQA methods still rely on conventional CNN-based visual backbones\cite{sjtuuav,oavqad}, which are less effective in capturing high-level semantic information and cross-modal interactions.

Recently, Vision-Language Models (VLMs) and Audio-Language Models (ALMs), such as CLIP\cite{clip} and CLAP\cite{clap}, have demonstrated strong semantic representation and cross-modal alignment capabilities through large-scale pre-training, making them promising for AVQA. However, directly fine-tuning these foundation models often introduces substantial computational cost and may cause catastrophic forgetting of pre-trained semantic knowledge. Therefore, efficiently leveraging foundation models for robust and semantic-aware AVQA remains an important challenge.

To address these issues, we construct a mixed-source AVQA database and propose a new AVQA framework based on VLMs and ALMs. The main contributions of this paper are summarized as follows:

Firstly, we build XGC-AVQA, the first mixed-source AVQA dataset covering PGC, UGC, and AIGC content. Specifically, XGC-AVQA contains 85 source videos, including 25 PGC, 35 UGC, and 25 AIGC samples, together with 1020 corresponding distorted versions. Compared with existing AVQA datasets, XGC-AVQA provides broader coverage of real-world and AI-generated multimedia scenarios. We further conduct comprehensive dataset analyses, including A/V attribute distribution analysis, questionnaire analysis, MOS distribution analysis, and audio/visual component impact analysis, to validate the diversity and reliability of the proposed dataset.

Secondly, we conduct systematic benchmark experiments on XGC-AVQA and two established AVQA datasets, including LIVE-SJTU\cite{livesjtu} and UnB-AVQ\cite{unbavq}. Considering that previous AVQA benchmarks mainly relied on hand-crafted features and lacked comprehensive evaluations of recent deep learning models, we design two categories of baseline models: Type I models use hand-crafted audio-visual features with Support Vector Regression (SVR), while Type II models adopt state-of-the-art deep feature extractors followed by MLP regression. Then we evaluate these two types of models on all mentioned datasets and make a comprehensive comparison analysis.

Thirdly, we propose XGCAVNet, an efficient semantic-prior-based AVQA framework built upon pre-trained CLIP and CLAP models. By incorporating a perceptual residual calibration module and a two-stage fine-tuning strategy, XGCAVNet effectively captures both high-level semantic representations and low-level perceptual distortions while avoiding heavy full-model fine-tuning. Extensive experiments demonstrate that XGCAVNet achieves state-of-the-art performance on multiple datasets and exhibits strong cross-domain generalization capability.

\begin{table*}[t]\small
\centering
\tabcolsep=0.008\linewidth
\caption{An Overview of AVQA Databases, where “Reference” means the number of reference audio-visual sequences, “A” , “V”, “C”, and “O” denote Audio, Video, Consistency, and Overall annotations.}
\begin{tabular}{ccccccc}
\toprule
Database      &Resolution & Duration & Reference & Scale   & Scope & Annotation    \\
\midrule
UnB-AVQ (EUSIPCO, 2014)\cite{unbavq} & 1280$\times$720 &8s &6 &72  & Compression & A + V + O \\
LIVE-SJTU (TIP, 2020)\cite{livesjtu}   &1920$\times$1080    &8s  &14 &336 &Compression & O\\
SJTU-UAV (TIP, 2023)\cite{sjtuuav} & 960$\times$720-1920$\times$1080 & 8s &- & 520 & UGC & O\\
OAVQAD+ (TIP, 2025)\cite{oavqad} & 8K  &6s  &25   &650      & ODV + Compression     &  O      \\
AGAVQA-MOS (ICML, 2025)\cite{agavqa} & 448$\times$256-2304$\times$1280 &-  & 386 & 3088 & AIGC & A + C + O \\
\rowcolor{gray!15}
\bf{XGC-AVQA (Ours)} &\textbf{1280$\times$720-1920$\times$1080} & \textbf{6s} & \textbf{85} &\textbf{1020} & \textbf{P/U/AIGC + Compression} &  \textbf{A + V + O}\\
\bottomrule
\end{tabular}

\label{tab:compare}
\end{table*}

\section{Related Works}
\label{section2}
\subsection{AVQA Databases}
AVQA methods evolve alongside dataset characteristics, as summarized in Table \ref{tab:compare}. Early databases like UnB-AVQ \cite{unbavq} and LIVE-SJTU \cite{livesjtu} (72 and 336 samples)  focus primarily on compression artifacts. Recent datasets shift toward real-world and UGC scenarios, such as SJTU-UAV \cite{sjtuuav}, which introduces authentic distortions (e.g., motion blur and illumination changes) across 520 sequences. Driven by ultra-high-definition technologies, OAVQAD+ \cite{oavqad} extends AVQA to 8K and omnidirectional content with 650 compression samples. More recently, the rise of AI-generated content has pushed the paradigm toward AIGC evaluation, exemplified by AGAVQA-MOS\cite{agavqa} with 3,088 multi-dimensionally annotated samples. However, a unified AVQA dataset bridging real-world and AI-generated media is still lacking to accurately model users' QoE in practical multimedia scenarios, limiting model generalization across diverse sources.

\subsection{No-Reference AVQA Methods}
AVQA methods can be categorized into full-reference (FR), reduced-reference (RR), and no-reference (NR) methods according to the availability of reference audio-visual signals. Since reference signals are usually unavailable in real-world applications, NR AVQA is more suitable for practical multimedia quality monitoring. Early NR AVQA methods usually extract handcrafted audio and visual quality features separately, and then combine them through simple fusion strategies such as linear regression, product models, or shallow learners \cite{livesjtu}. Although these methods provide initial attempts to model the joint influence of audio and video, their low-level descriptors and shallow fusion mechanisms are insufficient to capture complex cross-modal quality interactions.

Recently, deep learning-based NR AVQA methods have been explored. Cao et al. \cite{avqa1} introduce an attention-guided neural network that extracts salient visual features, models temporal dependencies with GRU, and fuses audio-visual representations at a late stage. For UGC scenarios, Cao et al. \cite{sjtuuav} further propose a deep NR AVQA model that jointly learns quality-aware audio and visual temporal representations. However, existing NR AVQA methods still mainly rely on low-level features or generic CNN-based representations, while high-level semantic priors from vision-language and audio-language models remain underexplored.

\subsection{Vision-Language and Audio-Language Models}
In recent years, VLMs, especially CLIP\cite{clip}, have shown powerful capabilities in high-level vision tasks like cross-modal retrieval and zero-shot recognition. To leverage these visual-textual priors for quality assessment, methods like CLIP-IQA\cite{clipiqa} utilize text prompts for zero-shot quality estimation. IPCE \cite{ipce} leverages CLIP to evaluate AI-generated images, and Q-CLIP \cite{qclip} extends this paradigm to video quality assessment via temporal frame extraction. Similarly, Audio-Language Models (ALMs), such as CLAP\cite{clap}, also utilize contrastive learning to align audio embeddings with textual descriptions, demonstrating strong potential in audio feature representation. However, the potential of VLMs and ALMs remains largely unexplored in the AVQA field.

\begin{figure*}[htb]
\begin{center}
   \includegraphics[width=1\linewidth]{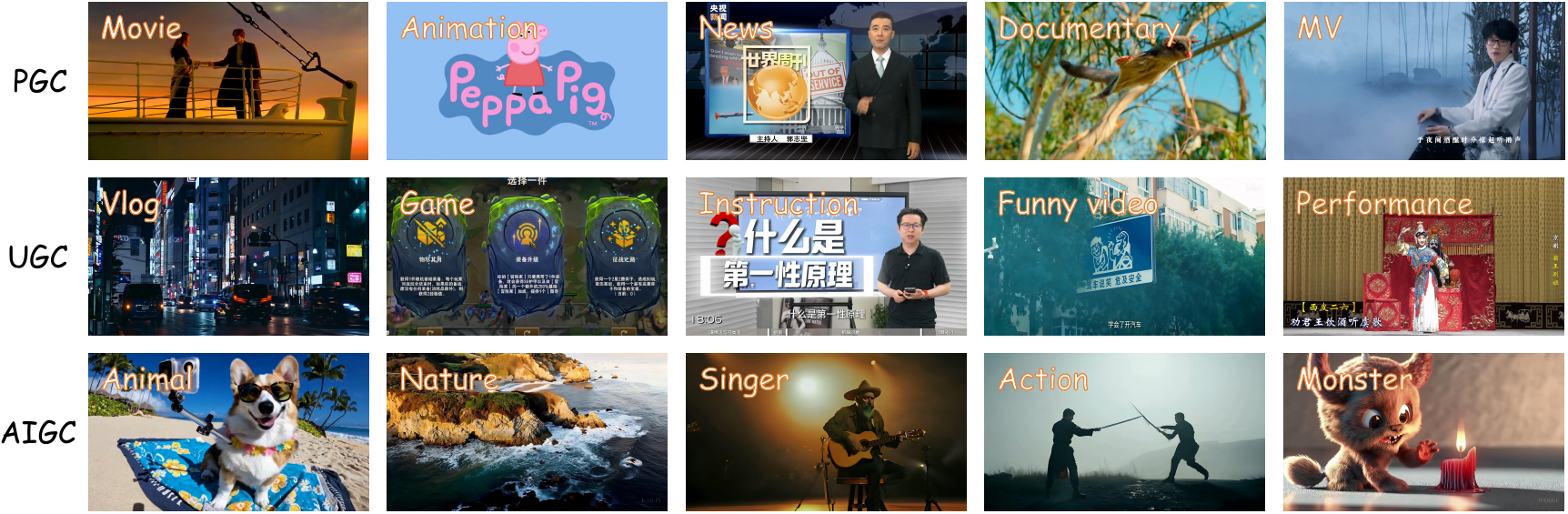}
\end{center}
\vspace{-0.6cm}
   \caption{The sample frames of the proposed XGC-AVQA dataset, including PGC, UGC, and AIGC samples.}
\label{frame}
\end{figure*}

\section{Construction of the XGC-AVQA Dataset}
\label{section3}
\subsection{Audio-Visual Content Collection}
\subsubsection{Source Contents}
To construct the XGC-AVQA dataset, we first collected 85 reference audio-visual (A/V) sequences, including 25 PGC, 35 UGC, and 25 AIGC clips. The reference A/V sequences were selected according to the following principles: (1) they should cover a wide range of categories and exhibit rich content, (2) each sequence must contain an audio track, (3) each sequence should be longer than 6 seconds, and (4) the spatial and temporal resolutions are constrained within a reasonable range, with video resolutions spanning from 1280×720 to 1920×1080 and frame rates ranging from 24 fps to 30 fps. All sequences were further segmented into 6-second clips for subsequent processing and evaluation. 

Specifically, for PGC videos, we collected 25 high-quality source contents spanning diverse categories such as movies, animations, news, documentaries, and music videos. For UGC videos, 35 source contents were collected from platforms such as Bilibili\cite{bili}, which is one of the largest online video-sharing platforms in China, and YouTube\cite{youtube}, covering a wide range of scenarios including vlogs, game streaming, instructions, funny videos, and recorded performances. As for AIGC content, the 25 samples were sourced from the publicly available AIGC AVQA dataset AGAVQA-MOS \cite{agavqa}. The sample frames of the source contents are shown in Fig.~\ref{frame}. 

\subsubsection{Distortion Process}
In the practical workflow of a video platform, creators first upload various contents such as PGC, UGC, and AIGC. Then the platform compresses the video and audio at different bitrates. Finally, the compressed A/V sequences are presented to the users. To simulate this process, we utilized the open-source tool, FFmpeg, to compress the reference A/V sequences. Specifically, the video streams were compressed using the HEVC encoder with four Constant Rate Factor (CRF) values (CRF = 16, 35, 42, and 49), while the audio streams were compressed utilizing the AAC encoder at three bitrate levels (bitrate = 128kbps, 32kbps, 16kbps). Then, we multiplexed each of the four compressed video levels with each of the three compressed audio levels to generate the final A/V sequences.

In summary, we applied 12 different distortion levels to 85 reference A/V sequences. Therefore, a total of 1020 = 85×4×3 compressed A/V sequences were generated for evaluation.

\subsection{Subjective Experiment}
To collect the perceptual quality ratings of XGC-AVQA, a subjective experiment was conducted with twenty participants, including 11 males and 9 females, aged 19–35. All participants provided informed consent before taking part in the subjective experiment. Video stimuli were presented at their native resolution on a 24.5-inch SANC monitor ($1920 \times 1080$ resolution) at a viewing distance of 90 cm, while audio stimuli were delivered through Sony WH-CH720N headphones.

Prior to the formal test, each subject read the instructions regarding the experimental requirements and underwent a brief training session with 20 introductory A/V sequences (excluded from the formal test) to adapt to the operation procedure and video types.
The formal experiment was split into three sessions of 340 A/V sequences each. The video presentation order was fully randomized per subject to avoid bias, and a mandatory minimum interval of 24 hours was enforced between consecutive sessions.

Evaluation was performed through a dedicated user interface where subjects watched/listened to the sequences and provided ratings. The scoring interface provided a continuous quality rating bar with a 0.1 interval, labeled with five Likert adjectives: Bad, Poor, Fair, Good, and Excellent. After each sequence, subjects assigned separate scores for audio quality, video quality, and overall A/V quality. The component-specific scores were employed to analyze the impact of individual A/V elements in \ref{impactAV}, whereas the overall scores served to establish the evaluation benchmark.

\begin{figure*}[t]
\centering

\includegraphics[width=1\textwidth]
{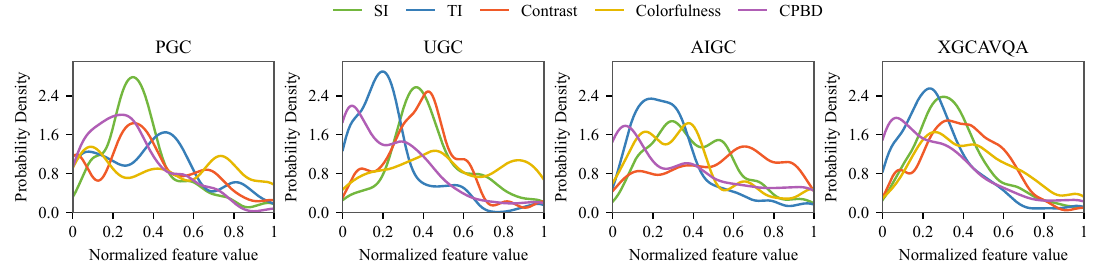}

\vspace{0.3cm}

\includegraphics[width=1\textwidth]
{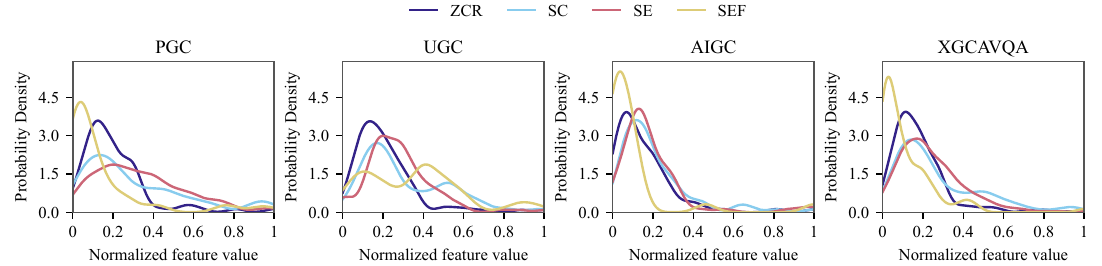}

\caption{Distribution comparisons of video and audio attributes among different datasets.}
\label{fig:attributes}
\end{figure*}

\subsection{Subjective Data Processing}
\label{process}
To reduce individual differences in subjective ratings, the raw scores $S_{ij}$ are normalized into Z-scores in accordance with the ITU BT.500 recommendation \cite{bt500}:
\begin{equation}
{{z}}_{ij}=\frac{S_{ij}-\mu_{i}}{\sigma_i},
\end{equation}
\begin{equation}
z^{'}_{ij} =  \frac{100(z_{ij}+3)}{6}
\end{equation}
\begin{equation}
\text{MOS}_{j} = \frac{1}{N}\displaystyle\sum_{i=1}^{N}z^{'}_{ij}
\end{equation}
where $S_{ij}$ is the raw score given by the $i$th subject to the $j$th A/V sequence, $\mu_{i}$ and $\sigma_i$ denote the mean score and standard deviation of the $i$th subject, $z^{'}_{ij}$ is the normalized score ranging from 0 to 100, $N$ is the total number of subjects, and $\text{MOS}_{j}$ means the average score of the $j$th A/V sequence.



\subsection{Dataset Analysis}

\subsubsection{A/V Attribute Distribution}
Fig.~\ref{fig:attributes} compares normalized audio-visual attributes across the PGC, UGC, and AIGC subsets and the complete XGC-AVQA dataset. The video attributes comprise Spatial Information (SI), Temporal Information (TI), contrast, colorfulness, and Cumulative Probability of Blur Detection (CPBD). The audio attributes comprise Zero-Crossing Rate (ZCR), Spectral Centroid (SC), Spectral Entropy (SE), and Short-term Energy Fluctuation (SEF). For video, PGC exhibits relatively concentrated SI and contrast distributions, whereas UGC shows more separated feature peaks and broader colorfulness variation. AIGC presents greater heterogeneity, with broad or multimodal distributions in SI, contrast, and colorfulness. For audio, PGC shows relatively broad SC and SE distributions, UGC exhibits a distinct bimodal SEF pattern, and AIGC is more concentrated toward lower normalized values, particularly for SEF. Combining the three content categories smooths several subset-specific peaks while retaining broad and long-tailed distributions. These results indicate that XGC-AVQA provides diverse audio-visual characteristics across different content-generation sources.

\begin{figure}[htb]
\begin{center}
   \includegraphics[width=1\linewidth]{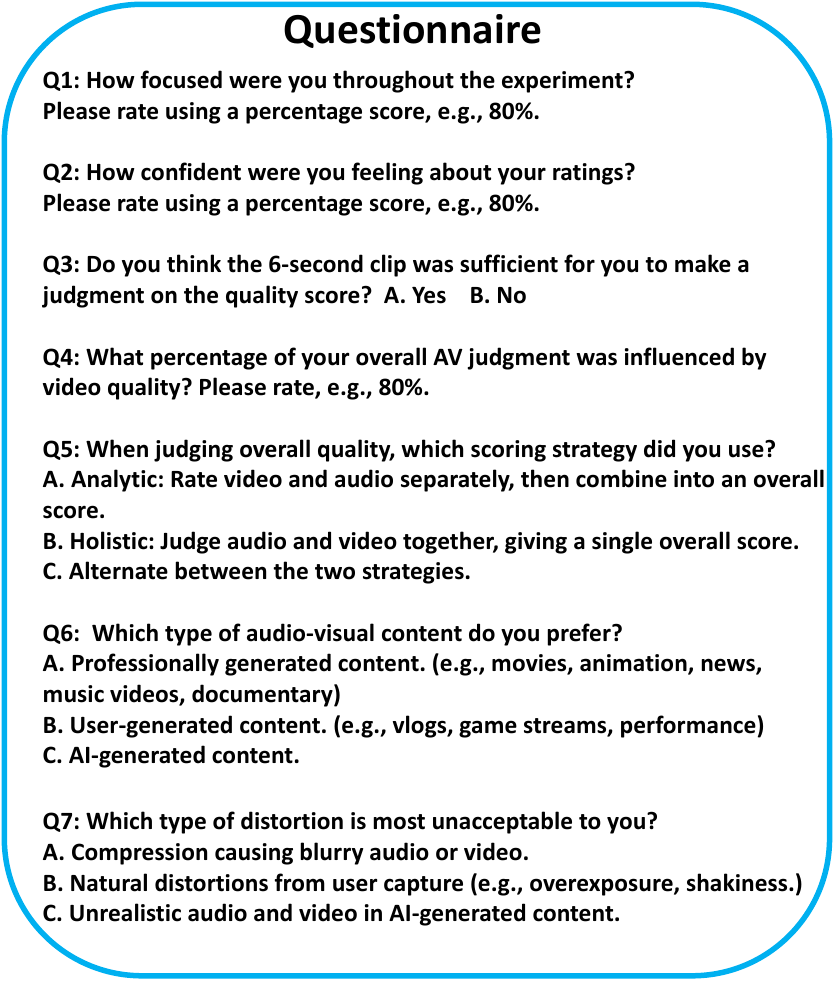}
\end{center}
\vspace{-0.6cm}
   \caption{The post-test questionnaire of the subjective experiment.}
\label{questionaire}
\end{figure}
\subsubsection{Questionnaire Results} 
\label{ques}

\begin{figure}[htb]
\begin{center}
   \includegraphics[width=1\linewidth]{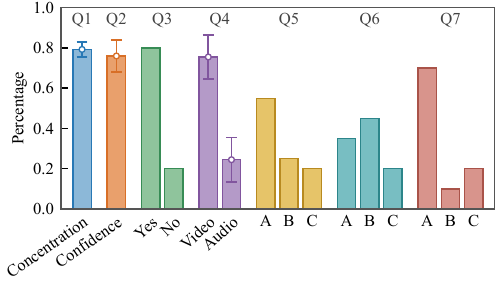}
\end{center}
\vspace{-0.6cm}
   \caption{The statistical results of the post-test questionnaire.}
\label{question_result}
\end{figure}

The post-test questionnaire is illustrated in Fig.~\ref{questionaire}, and the corresponding statistics are shown in Fig.~\ref{question_result}. Several observations can be drawn from the collected responses:

\begin{itemize}

\item \textbf{Subject engagement and confidence (Q1--Q3):}
Most participants reported high levels of attention and confidence throughout the experiment, supporting the reliability of the subjective ratings. Moreover, the majority agreed that the 6-second clips were sufficient for rating.

\item \textbf{Cross-modal contribution and scoring strategy (Q4--Q5):}
Participants estimated that video quality contributed $75.5\%$ to their overall AV quality judgment, whereas audio quality contributed $24.5\%$, revealing a clear visual dominance effect. Regarding evaluation strategies, $55.0\%$ of participants adopted an \emph{analytic} strategy (separate audio and video assessment before integration), while $25.0\%$ used a \emph{holistic} strategy and $20.0\%$ alternated between the two.

\item \textbf{Content preference and distortion sensitivity (Q6--Q7):}
UGC was the most preferred content type ($45.0\%$), followed by PGC ($35.0\%$) and AIGC ($20.0\%$). In terms of distortion sensitivity, $70.0\%$ of participants considered compression artifacts the most objectionable impairment, compared with unrealistic AIGC artifacts ($20.0\%$) and natural capture distortions ($10.0\%$).

\end{itemize}

\subsubsection{Overall MOS Distribution}

\begin{figure}[htb]
    \centering
    \vspace{0cm}
    \begin{minipage}[b]{0.49\linewidth}
        \centering
        \includegraphics[width=\linewidth]{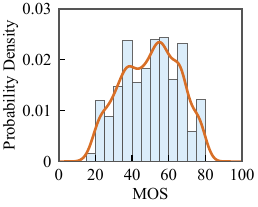}
        \\ \small (a)
    \end{minipage}
    \hfill
    \begin{minipage}[b]{0.49\linewidth}
        \centering
        \includegraphics[width=\linewidth]{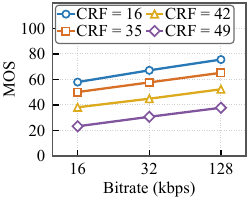}
        \\ \small (b)
    \end{minipage}
    \caption{Overall MOS analysis of XGC-AVQA: (a) MOS distribution and (b) MOS variation under different audio bitrates and video CRF levels.}
    \label{fig:mos}
\end{figure}

Fig.~\ref{fig:mos}(a) shows the probability density distribution of the overall MOSs of the proposed XGC-AVQA dataset. The MOS values cover a wide range, from 16.11 to 78.51, with most scores concentrated between 30 and 70.

This broad and balanced distribution indicates that XGC-AVQA provides diverse perceptual quality levels for AVQA benchmarking. Fig.~\ref{fig:mos}(b) further illustrates the relationship between overall MOSs and encoding parameters under different audio bitrates and video CRF levels. The MOSs generally increase with higher audio bitrates and lower CRF values, forming clear and consistent quality gradients. This demonstrates that the selected encoding parameters effectively generate well-separated perceptual quality levels.

\begin{figure}[htb]
    \centering
    \vspace{0cm}
    \begin{minipage}[b]{0.49\linewidth}
        \centering
        \includegraphics[width=\linewidth]{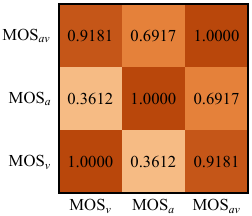}
        \\ \small (a)
    \end{minipage}
    \hfill 
    \begin{minipage}[b]{0.49\linewidth}
        \centering
        \includegraphics[width=\linewidth]{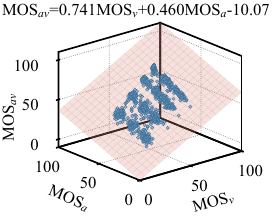}
        \\ \small (b)
    \end{minipage}
   \caption{Audio-visual component analysis of XGC-AVQA: (a) Correlation heat map among the audio, video and overall MOSs, and (b) fitted relationship among audio, video, and overall MOSs.}
    \label{fig:av}
\end{figure}

Following standard subjective evaluation protocols, we further analyze the statistical reliability of the processed MOSs. The average half-width of the 95\% confidence intervals
(CIs) over all sequences is 2.8676 on the 0--100 scale,
and the maximum half-width is 6.9499, indicating high inter-subject consistency and reliable subjective annotations.






\subsubsection{Impact of A/V Components}
\label{impactAV}


To investigate the contributions of audio and video quality to overall perceptual quality, we denote the mean audio, video, and overall scores as $\text{MOS}_a$, $\text{MOS}_v$, and $\text{MOS}_{av}$, respectively. All scores are obtained following the subjective data processing procedure described in Sec.~\ref{process}. Their relationships are illustrated in Fig.~\ref{fig:av}.

As shown in Fig.~\ref{fig:av}(a), $\text{MOS}_v$ exhibits a substantially stronger correlation with $\text{MOS}_{av}$ (0.9181) than $\text{MOS}_a$ (0.6917), while the correlation between $\text{MOS}_v$ and $\text{MOS}_a$ is relatively weak (0.3612). These results suggest that video quality contributes more significantly to overall perceptual quality than audio quality.

To further quantify their contributions, we fit two linear models. Using least-squares regression in Fig.~\ref{fig:av}(b), we obtain:
\begin{equation}
\text{MOS}_{av} = 0.741 \text{MOS}_v+0.460 \text{MOS}_a -10.07
\end{equation}
which achieves an $R^2$ of 0.9921. This result indicates that $\text{MOS}_{av}$ can be accurately modeled as a linear combination of $\text{MOS}_v$ and $\text{MOS}_a$.

In addition, based on the averaged responses to Q4 in Sec.~\ref{ques}, we derive:
\begin{equation}
\text{MOS}_{av} = 0.755\text{MOS}_v+0.245\text{MOS}_a
\end{equation}
yielding an $R^2$ of 0.9564. The consistency between the two models confirms the approximately linear relationship between overall perceptual quality and its audio and video components.

\section{A Benchmark for XGC-AVQA}
\label{section4}
In this section, we design two types of NR methods as benchmarks for XGC-AVQA. Both types follow a unified pipeline consisting of feature extraction and feature fusion, while differing in the specific implementations. Specifically, given an input video and its corresponding audio, we first extract quality-aware features:
\begin{equation}
\mathbf{f}_{v} = \mathcal{E}_V(video)
\end{equation}
\begin{equation}
\mathbf{f}_{a} = \mathcal{E}_A(audio)
\end{equation}
where $\mathcal{E}_V(\cdot)$ and $\mathcal{E}_A(\cdot)$ denote the visual and audio feature extractors, respectively, and $\mathbf{f}_{v}$ and $\mathbf{f}_{a}$ represent the extracted visual and audio features. And then we utilize $\mathbf{f}_{v}$ and $\mathbf{f}_{a}$ to conduct a regression task through feature fusion and get the final predicted scores. 
\subsection{Type I: Hand-crafted Features with SVM-Based Fusion for XGC-AVQA}
In Type I, handcrafted features are extracted from both modalities and concatenated for regression. The final quality score is predicted using a Support Vector Regressor (SVR):
\begin{equation}
Q_{av} = \text{SVR}(\mathbf{f}_{v}, \mathbf{f}_{a})
\end{equation}

Specifically, for audio, we utilize the RASTA-PLP\cite{rastaplp}, Mel-Frequency Cepstral Coefficients (MFCC), and Linear Predictive Cepstral Coefficients (LPCC) as feature extractors. Notably, we also include a “w/o AF” setting as a baseline to quantify the contribution of the
auditory modality to the overall quality perception in Type I. For video, we employ a variety of handcrafted quality metrics, including BRISQUE\cite{brisque}, BLIINDS\cite{bliinds}, TLVQM\cite{tlvqm}, NIQE\cite{niqe}, IL-NIQE\cite{ilniqe}, VIDEVAL\cite{videval}, and RAPIQUE\cite{rapique} to extract quality-aware video features. Notably, BLIINDS, TLVQM, VIDEVAL, and RAPIQUE are employed as VQA models, while BRISQUE, NIQE, and IL-NIQE serve as IQA benchmarks. To derive video quality-aware representations from the latter, the IQA-based features are computed and aggregated via mean pooling across every 6th frame.

\subsection{Type II: Deep Learning-Based Features with MLP-Based Fusion for XGC-AVQA}
In Type II, deep neural networks are employed to extract quality-aware features. These features are then fused and mapped to the final quality score using a three-layer MLP:
\begin{equation}
Q_{av} = \text{MLP}(\mathbf{f}_{v}, \mathbf{f}_{a})
\end{equation}

Specifically, we utilize four deep learning-based networks, VGGish\cite{vggish}, SoundNet\cite{soundnet}, Cao et al.\cite{sjtuuav}, and YamNET\cite{yamnet} to extract the audio features. For video, we apply VSFA\cite{vsfa}, FAST-VQA\cite{fastvqa}, FasterVQA\cite{fastervqa}, SimpleVQA\cite{simplevqa}, and DOVER\cite{dover} to extract the video features.

\section{Proposed Method}
\label{section5}

\begin{figure*}[htb]
\begin{center}
   \includegraphics[width=\linewidth]{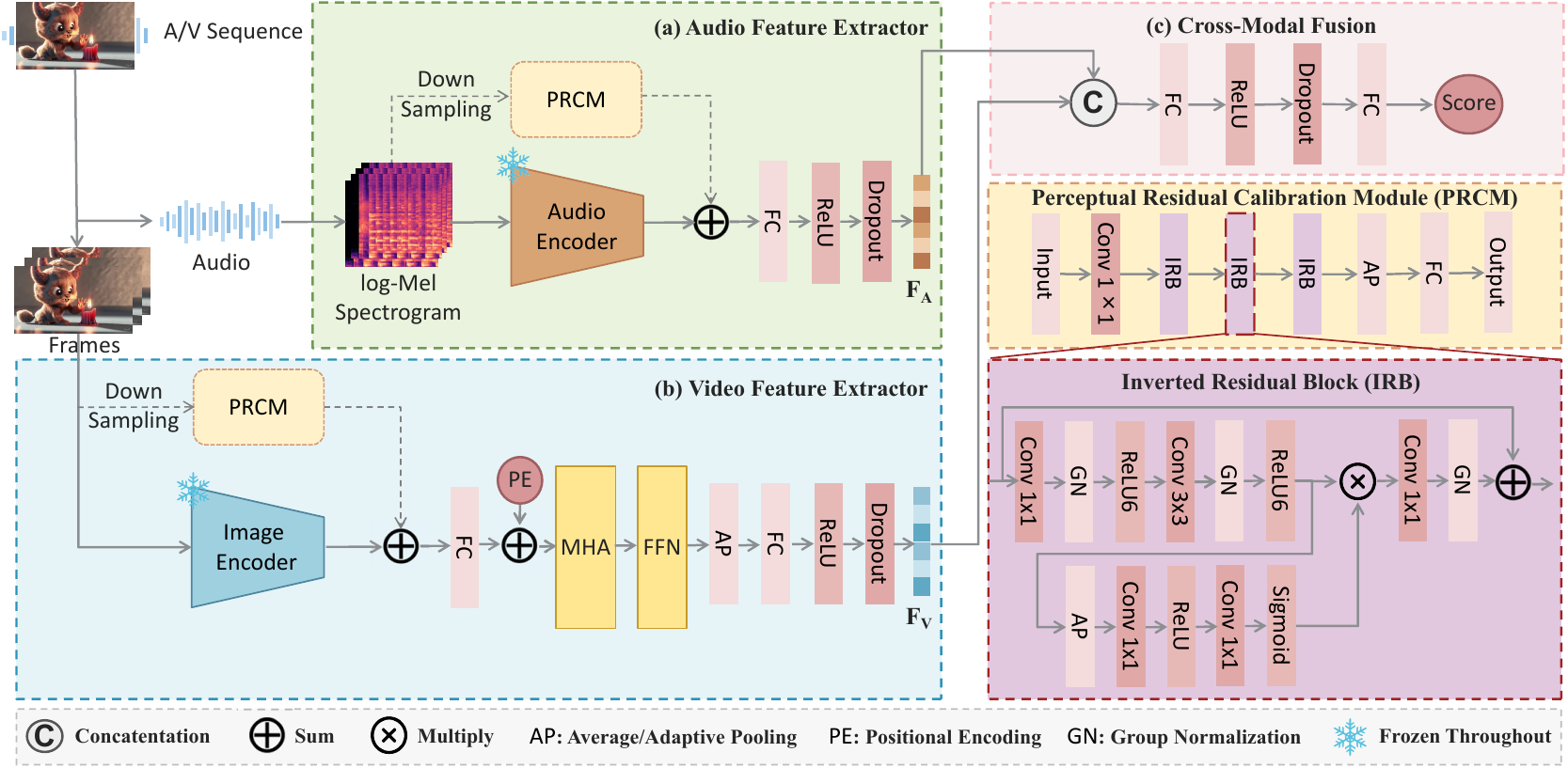}
\end{center}
\vspace{-0.6cm}
   \caption{The framework of the proposed XGCAVNet.(a) The audio branch combines semantic features from the frozen CLAP encoder with perceptual residuals extracted by PRCM. (b) The video branch combines frozen CLIP features with PRCM residuals and models temporal dependencies using a Transformer. (c) The audio and video features are fused to predict the overall quality score. PRCM employs hierarchical inverted residual blocks to capture multi-scale perceptual distortions.}
\vspace{-0.3cm}
\label{framework}
\end{figure*}

In this section, we introduce the proposed XGCAVNet for NR AVQA. Given an audio-visual sequence, XGCAVNet aims to predict a perceptual quality score $\hat{q}$ that is consistent with the subjective MOS. The whole framework of XGCAVNet is shown in Fig.~\ref{framework}. 

\subsection{Video Feature Extraction}
\label{subsec:video_feature_extraction}

For each input video, we uniformly sample $T$ frames from the whole sequence. Let $\mathbf{x}^v_t$ denote the $t$-th sampled frame, where $t=1,2,\ldots,T$. Each sampled frame is normalized using the CLIP mean and standard deviation before being fed into the CLIP image encoder. To extract high-level semantic visual representations, each sampled frame is first processed by a frozen CLIP image encoder:
\begin{equation}
\mathbf{f}^{\mathrm{clip}}_t
=
\Phi_v(\mathbf{x}^v_t),
\quad t=1,2,\ldots,T,
\end{equation}
where $\Phi_v(\cdot)$ denotes the frozen CLIP image encoder. The extracted CLIP feature is $\mathbf{f}^{\mathrm{clip}}_t\in\mathbb{R}^{D_v}$, where $D_v=1024$.

Although CLIP provides strong semantic priors, it may be less sensitive to fine-grained perceptual degradations such as blur, noise, compression artifacts, and texture distortion. To compensate for such visual quality cues, the sampled frames are further downsampled to a fixed spatial resolution of $224 \times 224$ and then fed into the proposed Perceptual Residual Calibration Module (PRCM). Specifically, the downsampled frame is denoted as $\tilde{\mathbf{x}}^v_t$. The PRCM is used to extract perceptual residual features from the visual signal, while its detailed architecture will be described in Sec.~\ref{subsec:prcm}. The residual feature of the $t$-th frame $\mathbf{r}^v_t$ is formulated as:
\begin{equation}
\mathbf{r}^v_t
=
\Psi_v(\tilde{\mathbf{x}}^v_t),
\quad t=1,2,\ldots,T,
\end{equation}
where $\Psi_v(\cdot)$ denotes the visual branch of PRCM. The residual feature has the same dimension as the CLIP feature, i.e., $\mathbf{r}^v_t\in\mathbb{R}^{D_v}$.

The CLIP feature $\mathbf{f}^{\mathrm{clip}}_t$ and the perceptual residual feature $\mathbf{r}^v_t$ are then combined through residual calibration to obtain the calibrated frame-level feature $\hat{\mathbf{f}}^v_t$:
\begin{equation}
\hat{\mathbf{f}}^v_t
=
\mathbf{f}^{\mathrm{clip}}_t
+
\mathbf{r}^v_t.
\end{equation}
In this way, $\hat{\mathbf{f}}^v_t$ preserves the high-level semantic information from CLIP while incorporating low-level perceptual degradation cues from PRCM. The calibrated visual feature sequence $\hat{\mathbf{X}}_v$ is denoted as:
\begin{equation}
\hat{\mathbf{X}}_v
=
[
\hat{\mathbf{f}}^v_1,
\hat{\mathbf{f}}^v_2,
\ldots,
\hat{\mathbf{f}}^v_T
].
\end{equation}

Since perceptual video quality is affected by temporal variations, the calibrated frame-level features are further modeled by a Transformer encoder. First, an FC layer is used as a linear projection to map the calibrated features $\hat{\mathbf{X}}_v$ into a hidden space and get $\mathbf{E}_v$:
\begin{equation}
\mathbf{E}_v
=
\mathrm{FC}
\left(
\hat{\mathbf{X}}_v
\right).
\end{equation}

To preserve the temporal order of the sampled frames, a sinusoidal positional encoding $\mathbf{P}_v$ is added to the projected visual tokens:
\begin{equation}
\mathbf{Z}^{0}_v
=
\mathbf{E}_v
+
\mathbf{P}_v,
\end{equation}
where $\mathbf{Z}^{0}_v$ denotes the input sequence of the Transformer encoder. Then, the visual sequence is processed by the Transformer encoder as follows:
\begin{equation}
\mathbf{U}^l_v
=
\mathrm{LN}
\left(
\mathbf{Z}^{l-1}_v
+
\mathrm{MHA}
\left(
\mathbf{Z}^{l-1}_v
\right)
\right),
\end{equation}
\begin{equation}
\mathbf{Z}^l_v
=
\mathrm{LN}
\left(
\mathbf{U}^l_v
+
\mathrm{FFN}
\left(
\mathbf{U}^l_v
\right)
\right),
\quad l=1,2,\ldots,L,
\end{equation}
where $\mathrm{MHA}(\cdot)$, $\mathrm{FFN}(\cdot)$, and $\mathrm{LN}(\cdot)$ denote multi-head self-attention, feed-forward network, and layer normalization, respectively. In our model, one Transformer encoder block with eight attention heads is adopted.

After temporal modeling, average pooling is applied along the temporal dimension to aggregate the frame-level tokens into a video-level representation $\bar{\mathbf{f}}_v$:
\begin{equation}
\bar{\mathbf{f}}_v
=
\frac{1}{T}
\sum_{t=1}^{T}
\mathbf{z}^L_{v,t},
\end{equation}
where $\mathbf{z}^L_{v,t}$ denotes the $t$-th output token of the final Transformer layer. Finally, the pooled representation is passed through a lightweight projection head consisting of an FC layer, ReLU activation, and dropout:
\begin{equation}
\mathbf{F}_v
=
\mathrm{Dropout}
\left(
\mathrm{ReLU}
\left(
\mathrm{FC}
\left(
\bar{\mathbf{f}}_v
\right)
\right)
\right),
\end{equation}
where $\mathbf{F}_v$ denotes the final video feature for subsequent cross-modal fusion and quality regression.

\subsection{Audio Feature Extraction}
\label{subsec:audio_feature_extraction}

For each input video, the corresponding audio signal is first extracted and converted into a log-Mel spectrogram. Let $\mathbf{x}^a$ denote the input audio waveform, and its log-Mel spectrogram is represented as $\mathbf{s}^a$. To extract high-level semantic audio representations, the log-Mel spectrogram is first fed into a frozen CLAP audio encoder:
\begin{equation}
\mathbf{f}^{\mathrm{clap}}
=
\Phi_a(\mathbf{s}^a),
\end{equation}
where $\Phi_a(\cdot)$ denotes the frozen CLAP audio encoder. The extracted CLAP feature is denoted as $\mathbf{f}^{\mathrm{clap}}\in\mathbb{R}^{D_a}$.

Similar to the visual branch, we also introduce an audio PRCM to compensate for the limited sensitivity of CLAP to fine-grained perceptual degradations. Specifically, the log-Mel spectrogram is downsampled to obtain $\tilde{\mathbf{s}}^a$, which is then fed into the audio branch of PRCM for residual feature extraction:
\begin{equation}
\mathbf{r}^a
=
\Psi_a(\tilde{\mathbf{s}}^a),
\end{equation}
where $\Psi_a(\cdot)$ denotes the audio branch of PRCM. The residual feature has the same dimension as the CLAP feature, i.e., $\mathbf{r}^a\in\mathbb{R}^{D_a}$.

The CLAP feature and the perceptual residual feature are then combined through residual calibration to obtain the calibrated audio feature $\hat{\mathbf{f}}^a$:
\begin{equation}
\hat{\mathbf{f}}^a
=
\mathbf{f}^{\mathrm{clap}}
+
\mathbf{r}^a.
\end{equation}
In this way, $\hat{\mathbf{f}}^a$ preserves the high-level semantic information from CLAP while incorporating low-level perceptual degradation cues from PRCM.

Finally, the calibrated audio feature is passed through a lightweight projection head consisting of an FC layer, ReLU activation, and dropout:
\begin{equation}
\mathbf{F}_a
=
\mathrm{Dropout}
\left(
\mathrm{ReLU}
\left(
\mathrm{FC}
\left(
\hat{\mathbf{f}}^a
\right)
\right)
\right),
\end{equation}
where $\mathbf{F}_a$ denotes the final audio feature for subsequent cross-modal fusion and quality regression.

\subsection{Cross-Modal Fusion and Quality Regression}
\label{subsec:cross_modal_fusion}

Given the final video feature $\mathbf{F}_{v}$ and audio feature $\mathbf{F}_{a}$, we concatenate them to form a joint audio-visual representation:
\begin{equation}
\mathbf{F}_{A/V}
=
\mathrm{concat}(
\mathbf{F}_{v},
\mathbf{F}_{a}
),
\end{equation}
The concatenated feature is then fed into a lightweight regression head to predict the final audio-visual quality score. Specifically, the regression MLP head consists of two FC layers, a ReLU activation, and a dropout:
\begin{equation}
\hat{q}'
=
\mathrm{FC}
\left(
\mathrm{Dropout}
\left(
\mathrm{ReLU}
\left(
\mathrm{FC}
\left(
\mathbf{F}_{A/V}
\right)
\right)
\right)
\right),
\end{equation}
where $\hat{q}'$ denotes the normalized predicted audio-visual quality score.

\subsection{Perceptual Residual Calibration Module (PRCM)}
\label{subsec:prcm}
To incorporate fine-grained perceptual cues that are not fully captured by frozen CLIP and CLAP encoders, we propose a lightweight Perceptual Residual Calibration Module (PRCM). The PRCM is designed as an efficient residual adapter that refines both visual and audio representations via learned perceptual correction, while keeping the pretrained semantic backbones unchanged.

The PRCM adopts an inverted residual design with depthwise separable convolutions and channel-wise recalibration. It consists of a $1\times1$ channel expansion projection, three Inverted Residual Blocks (IRBs) with squeeze-and-excitation (SE) mechanism for adaptive channel recalibration, and a global aggregation operator implemented by adaptive average pooling, followed by a linear projection layer. Specifically, the residual term is computed as:
\begin{equation}
\mathbf{r}
=
\mathrm{FC}
\left(
\mathrm{AP}
\left(
\mathrm{IRB}_{\times 3}
\left(
\mathrm{Conv}_{1\times1}
\left(
\mathbf{f}^{\mathrm{in}}
\right)
\right)
\right)
\right),
\end{equation}

Notably, inspired by \cite{mobilenet}, the IRB stack is not a simple serial stacking of same-scale residual blocks. Instead, it forms a hierarchical feature refinement pipeline with progressive downsampling, enabling the module to capture multi-scale distortion patterns such as blur, noise, and compression artifacts under different spatial resolutions, whose specific structure is shown in Fig.~\ref{framework}.

In this way, PRCM serves as a plug-and-play residual calibration unit that injects distortion-aware corrective signals into pretrained semantic representations, thereby enhancing sensitivity to low-level perceptual artifacts without modifying the frozen CLIP and CLAP backbones.

\begin{table*}[t]
\centering
\caption{Performance comparison of the Type I Hand-crafted Benchmarks and our proposed XGCAVNet on the three AVQA databases. Mean and Std of the performance are reported. The best and second-best results are \textbf{bolded} and \underline{underlined}, respectively.}
\label{type1}
\small
\setlength{\tabcolsep}{4pt}

\definecolor{statsblue}{HTML}{7088A3} 

\resizebox{\textwidth}{!}{
\begin{tabular}{lcccccccccccc}
\toprule
Dataset & \multicolumn{12}{c}{XGC-AVQA} \\
\midrule
& \multicolumn{4}{c}{\textbf{SRCC}$\uparrow$ (\text{Std})} 
& \multicolumn{4}{c}{\textbf{PLCC}$\uparrow$ (\text{Std})} 
& \multicolumn{4}{c}{\textbf{KRCC}$\uparrow$ (\text{Std})} \\
\cmidrule(lr){2-5} \cmidrule(lr){6-9} \cmidrule(lr){10-13}
Model 
& w/o AF & RASTA-PLP & MFCC & LPCC
& w/o AF & RASTA-PLP & MFCC & LPCC
& w/o AF & RASTA-PLP & MFCC & LPCC \\
\midrule
BRISQUE 
& 0.7137 (\textcolor{statsblue}{.0485}) & 0.7729 (\textcolor{statsblue}{.0509}) & 0.6814 (\textcolor{statsblue}{.0702}) & 0.7511 (\textcolor{statsblue}{.0536})
& 0.7333 (\textcolor{statsblue}{.0464}) & 0.7896 (\textcolor{statsblue}{.0447}) & 0.6976 (\textcolor{statsblue}{.0655}) & 0.7610 (\textcolor{statsblue}{.0492})
& 0.5181 (\textcolor{statsblue}{.0418}) & 0.5836 (\textcolor{statsblue}{.0487}) & 0.5012 (\textcolor{statsblue}{.0593}) & 0.5612 (\textcolor{statsblue}{.0500}) \\

BLIINDS 
& 0.6863 (\textcolor{statsblue}{.0561}) & 0.7352 (\textcolor{statsblue}{.0552}) & 0.6802 (\textcolor{statsblue}{.0604}) & 0.7120 (\textcolor{statsblue}{.0597})
& 0.7001 (\textcolor{statsblue}{.0479}) & 0.7503 (\textcolor{statsblue}{.0483}) & 0.6933 (\textcolor{statsblue}{.0552}) & 0.7244 (\textcolor{statsblue}{.0525})
& 0.4957 (\textcolor{statsblue}{.0454}) & 0.5462 (\textcolor{statsblue}{.0503}) & 0.4946 (\textcolor{statsblue}{.0508}) & 0.5249 (\textcolor{statsblue}{.0499}) \\

TLVQM 
& 0.7277 (\textcolor{statsblue}{.0427}) & 0.7970 (\textcolor{statsblue}{.0400}) & 0.7493 (\textcolor{statsblue}{.0529}) & 0.7931 (\textcolor{statsblue}{.0450})
& 0.7421 (\textcolor{statsblue}{.0400}) & 0.8061 (\textcolor{statsblue}{.0360}) & 0.7607 (\textcolor{statsblue}{.0491}) & 0.7976 (\textcolor{statsblue}{.0419})
& 0.5282 (\textcolor{statsblue}{.0388}) & 0.6001 (\textcolor{statsblue}{.0409}) & 0.5579 (\textcolor{statsblue}{.0497}) & 0.5967 (\textcolor{statsblue}{.0459}) \\

NIQE 
& 0.5694 (\textcolor{statsblue}{.0615}) & 0.6285 (\textcolor{statsblue}{.0607}) & 0.5313 (\textcolor{statsblue}{.0670}) & 0.6153 (\textcolor{statsblue}{.0564})
& 0.6309 (\textcolor{statsblue}{.0533}) & 0.6588 (\textcolor{statsblue}{.0572}) & 0.5586 (\textcolor{statsblue}{.0637}) & 0.6358 (\textcolor{statsblue}{.0529})
& 0.4010 (\textcolor{statsblue}{.0474}) & 0.4534 (\textcolor{statsblue}{.0502}) & 0.3769 (\textcolor{statsblue}{.0522}) & 0.4395 (\textcolor{statsblue}{.0469}) \\

IL-NIQE 
& 0.6217 (\textcolor{statsblue}{.0637}) & 0.7007 (\textcolor{statsblue}{.0685}) & 0.6553 (\textcolor{statsblue}{.0752}) & 0.7139 (\textcolor{statsblue}{.0611})
& 0.6520 (\textcolor{statsblue}{.0605}) & 0.7199 (\textcolor{statsblue}{.0640}) & 0.6774 (\textcolor{statsblue}{.0705}) & 0.7333 (\textcolor{statsblue}{.0563})
& 0.4426 (\textcolor{statsblue}{.0523}) & 0.5152 (\textcolor{statsblue}{.0617}) & 0.4785 (\textcolor{statsblue}{.0650}) & 0.5270 (\textcolor{statsblue}{.0558}) \\

VIDEVAL 
& 0.7420 (\textcolor{statsblue}{.0422}) & \underline{0.8133 (\textcolor{statsblue}{.0407})} & 0.7587 (\textcolor{statsblue}{.0636}) & 0.7946 (\textcolor{statsblue}{.0443})
& 0.7587 (\textcolor{statsblue}{.0380}) & \underline{0.8267 (\textcolor{statsblue}{.0365})} & 0.7696 (\textcolor{statsblue}{.0604}) & 0.8015 (\textcolor{statsblue}{.0401})
& 0.5453 (\textcolor{statsblue}{.0371}) & \underline{0.6279 (\textcolor{statsblue}{.0425})} & 0.5765 (\textcolor{statsblue}{.0591}) & 0.6050 (\textcolor{statsblue}{.0449}) \\

RAPIQUE 
& 0.7079 (\textcolor{statsblue}{.0519}) & 0.7661 (\textcolor{statsblue}{.0518}) & 0.7381 (\textcolor{statsblue}{.0522}) & 0.7834 (\textcolor{statsblue}{.0488})
& 0.7265 (\textcolor{statsblue}{.0466}) & 0.7773 (\textcolor{statsblue}{.0457}) & 0.7521 (\textcolor{statsblue}{.0465}) & 0.7936 (\textcolor{statsblue}{.0432})
& 0.5151 (\textcolor{statsblue}{.0452}) & 0.5754 (\textcolor{statsblue}{.0493}) & 0.5462 (\textcolor{statsblue}{.0473}) & 0.5913 (\textcolor{statsblue}{.0483}) \\

\rowcolor{gray!15}
XGCAVNet 
& \multicolumn{4}{c}{\textbf{0.9509 (\textcolor{statsblue}{.0189})}}
& \multicolumn{4}{c}{\textbf{0.9544 (\textcolor{statsblue}{.0169})}}
& \multicolumn{4}{c}{\textbf{0.8107 (\textcolor{statsblue}{.0327})}} \\

\rowcolor{gray!15}
\textit{Improvement} 
& \multicolumn{4}{c}{\textcolor{red}{\textbf{+13.76\%}}}
& \multicolumn{4}{c}{\textcolor{red}{\textbf{+12.77\%}}}
& \multicolumn{4}{c}{\textcolor{red}{\textbf{+18.28\%}}} \\

\midrule

Dataset & \multicolumn{12}{c}{LIVE-SJTU} \\
\midrule
& \multicolumn{4}{c}{\textbf{SRCC}$\uparrow$ (\text{Std})} 
& \multicolumn{4}{c}{\textbf{PLCC}$\uparrow$ (\text{Std})} 
& \multicolumn{4}{c}{\textbf{KRCC}$\uparrow$ (\text{Std})} \\
\cmidrule(lr){2-5} \cmidrule(lr){6-9} \cmidrule(lr){10-13}
Model 
& w/o AF & RASTA-PLP & MFCC & LPCC
& w/o AF & RASTA-PLP & MFCC & LPCC
& w/o AF & RASTA-PLP & MFCC & LPCC \\
\midrule

BRISQUE 
& 0.5557 (\textcolor{statsblue}{.1340}) & 0.8096 (\textcolor{statsblue}{.0816}) & 0.8236 (\textcolor{statsblue}{.0589}) & 0.8113 (\textcolor{statsblue}{.0727})
& 0.5960 (\textcolor{statsblue}{.0936}) & 0.8246 (\textcolor{statsblue}{.0763}) & 0.8358 (\textcolor{statsblue}{.0595}) & 0.8193 (\textcolor{statsblue}{.0675})
& 0.4032 (\textcolor{statsblue}{.1002}) & 0.6312 (\textcolor{statsblue}{.0853}) & 0.6432 (\textcolor{statsblue}{.0645}) & 0.6326 (\textcolor{statsblue}{.0773}) \\

BLIINDS 
& 0.6047 (\textcolor{statsblue}{.0772}) & 0.8629 (\textcolor{statsblue}{.0389}) & \underline{0.8645 (\textcolor{statsblue}{.0384})} & 0.8612 (\textcolor{statsblue}{.0396})
& 0.6277 (\textcolor{statsblue}{.0636}) & 0.8744 (\textcolor{statsblue}{.0361}) & \underline{0.8790 (\textcolor{statsblue}{.0389})} & 0.8676 (\textcolor{statsblue}{.0423})
& 0.4369 (\textcolor{statsblue}{.0634}) & 0.6839 (\textcolor{statsblue}{.0520}) & 0.6860 (\textcolor{statsblue}{.0503}) & \underline{0.6867 (\textcolor{statsblue}{.0516})} \\

TLVQM 
& 0.5419 (\textcolor{statsblue}{.1246}) & 0.7858 (\textcolor{statsblue}{.0899}) & 0.8286 (\textcolor{statsblue}{.0673}) & 0.7858 (\textcolor{statsblue}{.0847})
& 0.5595 (\textcolor{statsblue}{.1031}) & 0.7945 (\textcolor{statsblue}{.0794}) & 0.8342 (\textcolor{statsblue}{.0577}) & 0.7937 (\textcolor{statsblue}{.0743})
& 0.3937 (\textcolor{statsblue}{.0966}) & 0.6056 (\textcolor{statsblue}{.0949}) & 0.6464 (\textcolor{statsblue}{.0747}) & 0.6053 (\textcolor{statsblue}{.0900}) \\

NIQE 
& 0.4898 (\textcolor{statsblue}{.1378}) & 0.7024 (\textcolor{statsblue}{.1114}) & 0.7224 (\textcolor{statsblue}{.1000}) & 0.7241 (\textcolor{statsblue}{.1048})
& 0.5644 (\textcolor{statsblue}{.1008}) & 0.7330 (\textcolor{statsblue}{.1154}) & 0.7656 (\textcolor{statsblue}{.0906}) & 0.7566 (\textcolor{statsblue}{.0878})
& 0.3480 (\textcolor{statsblue}{.1012}) & 0.5200 (\textcolor{statsblue}{.0984}) & 0.5368 (\textcolor{statsblue}{.0898}) & 0.5430 (\textcolor{statsblue}{.0951}) \\

IL-NIQE 
& 0.6103 (\textcolor{statsblue}{.1145}) & 0.7584 (\textcolor{statsblue}{.1188}) & 0.8069 (\textcolor{statsblue}{.0902}) & 0.7341 (\textcolor{statsblue}{.1496})
& 0.6330 (\textcolor{statsblue}{.0999}) & 0.7852 (\textcolor{statsblue}{.1001}) & 0.8195 (\textcolor{statsblue}{.0818}) & 0.7662 (\textcolor{statsblue}{.1164})
& 0.4515 (\textcolor{statsblue}{.0931}) & 0.5874 (\textcolor{statsblue}{.1137}) & 0.6310 (\textcolor{statsblue}{.0972}) & 0.5701 (\textcolor{statsblue}{.1324}) \\

VIDEVAL 
& 0.5771 (\textcolor{statsblue}{.1156}) & 0.8314 (\textcolor{statsblue}{.0683}) & 0.8551 (\textcolor{statsblue}{.0510}) & 0.8143 (\textcolor{statsblue}{.0796})
& 0.6035 (\textcolor{statsblue}{.0846}) & 0.8429 (\textcolor{statsblue}{.0642}) & 0.8641 (\textcolor{statsblue}{.0496}) & 0.8288 (\textcolor{statsblue}{.0648})
& 0.4224 (\textcolor{statsblue}{.0894}) & 0.6541 (\textcolor{statsblue}{.0733}) & 0.6791 (\textcolor{statsblue}{.0586}) & 0.6372 (\textcolor{statsblue}{.0829}) \\

RAPIQUE 
& 0.5932 (\textcolor{statsblue}{.0845}) & 0.6360 (\textcolor{statsblue}{.0845}) & 0.6756 (\textcolor{statsblue}{.0838}) & 0.6545 (\textcolor{statsblue}{.0868})
& 0.6111 (\textcolor{statsblue}{.0802}) & 0.6410 (\textcolor{statsblue}{.0744}) & 0.6861 (\textcolor{statsblue}{.0714}) & 0.6587 (\textcolor{statsblue}{.0804})
& 0.4306 (\textcolor{statsblue}{.0676}) & 0.4624 (\textcolor{statsblue}{.0692}) & 0.4951 (\textcolor{statsblue}{.0700}) & 0.4850 (\textcolor{statsblue}{.0720}) \\

\rowcolor{gray!15}
XGCAVNet 
& \multicolumn{4}{c}{\textbf{0.9641 (\textcolor{statsblue}{.0138})}}
& \multicolumn{4}{c}{\textbf{0.9684 (\textcolor{statsblue}{.0150})}}
& \multicolumn{4}{c}{\textbf{0.8459 (\textcolor{statsblue}{.0315})}} \\

\rowcolor{gray!15}
\textit{Improvement} 
& \multicolumn{4}{c}{\textcolor{red}{\textbf{+9.96\%}}}
& \multicolumn{4}{c}{\textcolor{red}{\textbf{+8.94\%}}}
& \multicolumn{4}{c}{\textcolor{red}{\textbf{+15.92\%}}} \\

\midrule

Dataset & \multicolumn{12}{c}{UnB-AVQ} \\
\midrule
& \multicolumn{4}{c}{\textbf{SRCC}$\uparrow$ (\text{Std})} 
& \multicolumn{4}{c}{\textbf{PLCC}$\uparrow$ (\text{Std})} 
& \multicolumn{4}{c}{\textbf{KRCC}$\uparrow$ (\text{Std})} \\
\cmidrule(lr){2-5} \cmidrule(lr){6-9} \cmidrule(lr){10-13}
Model 
& w/o AF & RASTA-PLP & MFCC & LPCC
& w/o AF & RASTA-PLP & MFCC & LPCC
& w/o AF & RASTA-PLP & MFCC & LPCC \\
\midrule

BRISQUE 
& 0.7140 (\textcolor{statsblue}{.2390}) & 0.7543 (\textcolor{statsblue}{.1449}) & 0.6165 (\textcolor{statsblue}{.1521}) & 0.6418 (\textcolor{statsblue}{.1831})
& 0.8490 (\textcolor{statsblue}{.0727}) & 0.7799 (\textcolor{statsblue}{.1052}) & 0.7623 (\textcolor{statsblue}{.0811}) & 0.7133 (\textcolor{statsblue}{.1797})
& 0.5946 (\textcolor{statsblue}{.2615}) & 0.6191 (\textcolor{statsblue}{.1732}) & 0.4785 (\textcolor{statsblue}{.1269}) & 0.5018 (\textcolor{statsblue}{.1655}) \\

BLIINDS 
& 0.7691 (\textcolor{statsblue}{.2363}) & \underline{0.8391 (\textcolor{statsblue}{.1021})} & 0.7281 (\textcolor{statsblue}{.2633}) & 0.8097 (\textcolor{statsblue}{.0786})
& 0.8119 (\textcolor{statsblue}{.1167}) & 0.8848 (\textcolor{statsblue}{.0903}) & 0.7789 (\textcolor{statsblue}{.1686}) & 0.8027 (\textcolor{statsblue}{.0985})
& 0.6740 (\textcolor{statsblue}{.2120}) & \underline{0.7152 (\textcolor{statsblue}{.1192})} & 0.6148 (\textcolor{statsblue}{.2572}) & 0.6730 (\textcolor{statsblue}{.0811}) \\

TLVQM 
& 0.7920 (\textcolor{statsblue}{.1101}) & 0.8315 (\textcolor{statsblue}{.1201}) & 0.7285 (\textcolor{statsblue}{.1785}) & 0.7969 (\textcolor{statsblue}{.0756})
& 0.8266 (\textcolor{statsblue}{.1168}) & 0.8721 (\textcolor{statsblue}{.0768}) & 0.8065 (\textcolor{statsblue}{.1556}) & 0.8269 (\textcolor{statsblue}{.0866})
& 0.6710 (\textcolor{statsblue}{.1334}) & 0.6930 (\textcolor{statsblue}{.1581}) & 0.5930 (\textcolor{statsblue}{.1776}) & 0.6436 (\textcolor{statsblue}{.0933}) \\

NIQE 
& 0.4843 (\textcolor{statsblue}{.4367}) & 0.7923 (\textcolor{statsblue}{.0790}) & 0.7322 (\textcolor{statsblue}{.1862}) & 0.6799 (\textcolor{statsblue}{.1628})
& 0.6445 (\textcolor{statsblue}{.2201}) & 0.7871 (\textcolor{statsblue}{.1413}) & 0.8469 (\textcolor{statsblue}{.0991}) & 0.7619 (\textcolor{statsblue}{.1036})
& 0.3926 (\textcolor{statsblue}{.3904}) & 0.6718 (\textcolor{statsblue}{.0949}) & 0.6082 (\textcolor{statsblue}{.1526}) & 0.5424 (\textcolor{statsblue}{.1632}) \\

IL-NIQE 
& 0.6455 (\textcolor{statsblue}{.3140}) & 0.7572 (\textcolor{statsblue}{.2838}) & 0.7417 (\textcolor{statsblue}{.2897}) & 0.7697 (\textcolor{statsblue}{.2506})
& 0.8567 (\textcolor{statsblue}{.0758}) & 0.8407 (\textcolor{statsblue}{.0946}) & \underline{0.8979 (\textcolor{statsblue}{.0463})} & 0.8656 (\textcolor{statsblue}{.0836})
& 0.5094 (\textcolor{statsblue}{.3062}) & 0.6724 (\textcolor{statsblue}{.2914}) & 0.6255 (\textcolor{statsblue}{.2958}) & 0.6464 (\textcolor{statsblue}{.2306}) \\

VIDEVAL 
& 0.6542 (\textcolor{statsblue}{.2394}) & 0.7455 (\textcolor{statsblue}{.2239}) & 0.6501 (\textcolor{statsblue}{.2187}) & 0.7276 (\textcolor{statsblue}{.1181})
& 0.7903 (\textcolor{statsblue}{.1511}) & 0.8486 (\textcolor{statsblue}{.0914}) & 0.7593 (\textcolor{statsblue}{.1776}) & 0.7845 (\textcolor{statsblue}{.0781})
& 0.5146 (\textcolor{statsblue}{.2392}) & 0.6015 (\textcolor{statsblue}{.2438}) & 0.5233 (\textcolor{statsblue}{.2110}) & 0.5909 (\textcolor{statsblue}{.1161}) \\

RAPIQUE 
& 0.6976 (\textcolor{statsblue}{.2706}) & 0.7892 (\textcolor{statsblue}{.2362}) & 0.7785 (\textcolor{statsblue}{.2697}) & 0.7829 (\textcolor{statsblue}{.2356})
& 0.8274 (\textcolor{statsblue}{.1151}) & 0.8323 (\textcolor{statsblue}{.1137}) & 0.8531 (\textcolor{statsblue}{.1149}) & 0.8801 (\textcolor{statsblue}{.0483})
& 0.5819 (\textcolor{statsblue}{.2858}) & 0.6958 (\textcolor{statsblue}{.2453}) & 0.6967 (\textcolor{statsblue}{.2807}) & 0.6797 (\textcolor{statsblue}{.2356}) \\

\rowcolor{gray!15}
XGCAVNet 
& \multicolumn{4}{c}{\textbf{0.8923 (\textcolor{statsblue}{.0820})}}
& \multicolumn{4}{c}{\textbf{0.9048 (\textcolor{statsblue}{.0581})}}
& \multicolumn{4}{c}{\textbf{0.7849 (\textcolor{statsblue}{.0972})}} \\

\rowcolor{gray!15}
\textit{Improvement} 
& \multicolumn{4}{c}{\textcolor{red}{\textbf{+5.32\%}}}
& \multicolumn{4}{c}{\textcolor{red}{\textbf{+0.69\%}}}
& \multicolumn{4}{c}{\textcolor{red}{\textbf{+6.97\%}}} \\

\midrule

Dataset & \multicolumn{12}{c}{W.A.} \\
\midrule
& \multicolumn{4}{c}{\textbf{SRCC}$\uparrow$ (\text{Std})} 
& \multicolumn{4}{c}{\textbf{PLCC}$\uparrow$ (\text{Std})} 
& \multicolumn{4}{c}{\textbf{KRCC}$\uparrow$ (\text{Std})} \\
\cmidrule(lr){2-5} \cmidrule(lr){6-9} \cmidrule(lr){10-13}
Model 
& w/o AF & RASTA-PLP & MFCC & LPCC
& w/o AF & RASTA-PLP & MFCC & LPCC
& w/o AF & RASTA-PLP & MFCC & LPCC \\
\midrule

BRISQUE 
& 0.6765 (\textcolor{statsblue}{.0782}) & 0.7806 (\textcolor{statsblue}{.0629}) & 0.7116 (\textcolor{statsblue}{.0717}) & 0.7597 (\textcolor{statsblue}{.0646})
& 0.7068 (\textcolor{statsblue}{.0589}) & 0.7973 (\textcolor{statsblue}{.0552}) & 0.7334 (\textcolor{statsblue}{.0649}) & 0.7723 (\textcolor{statsblue}{.0601})
& 0.4949 (\textcolor{statsblue}{.0666}) & 0.5966 (\textcolor{statsblue}{.0636}) & 0.5335 (\textcolor{statsblue}{.0639}) & 0.5750 (\textcolor{statsblue}{.0623}) \\

BLIINDS 
& 0.6713 (\textcolor{statsblue}{.0701}) & 0.7705 (\textcolor{statsblue}{.0537}) & 0.7260 (\textcolor{statsblue}{.0655}) & 0.7520 (\textcolor{statsblue}{.0559})
& 0.6887 (\textcolor{statsblue}{.0551}) & 0.7863 (\textcolor{statsblue}{.0476}) & 0.7413 (\textcolor{statsblue}{.0571}) & 0.7620 (\textcolor{statsblue}{.0524})
& 0.4908 (\textcolor{statsblue}{.0580}) & 0.5871 (\textcolor{statsblue}{.0542}) & 0.5457 (\textcolor{statsblue}{.0611}) & 0.5704 (\textcolor{statsblue}{.0519}) \\

TLVQM 
& 0.6872 (\textcolor{statsblue}{.0654}) & 0.7961 (\textcolor{statsblue}{.0557}) & 0.7669 (\textcolor{statsblue}{.0626}) & 0.7916 (\textcolor{statsblue}{.0559})
& 0.7034 (\textcolor{statsblue}{.0587}) & 0.8067 (\textcolor{statsblue}{.0483}) & 0.7803 (\textcolor{statsblue}{.0565}) & 0.7982 (\textcolor{statsblue}{.0518})
& 0.5038 (\textcolor{statsblue}{.0571}) & 0.6060 (\textcolor{statsblue}{.0595}) & 0.5805 (\textcolor{statsblue}{.0620}) & 0.6011 (\textcolor{statsblue}{.0587}) \\

NIQE 
& 0.5464 (\textcolor{statsblue}{.0984}) & 0.6541 (\textcolor{statsblue}{.0735}) & 0.5864 (\textcolor{statsblue}{.0807}) & 0.6441 (\textcolor{statsblue}{.0731})
& 0.6160 (\textcolor{statsblue}{.0729}) & 0.6827 (\textcolor{statsblue}{.0752}) & 0.6219 (\textcolor{statsblue}{.0718}) & 0.6705 (\textcolor{statsblue}{.0637})
& 0.3881 (\textcolor{statsblue}{.0774}) & 0.4801 (\textcolor{statsblue}{.0638}) & 0.4262 (\textcolor{statsblue}{.0661}) & 0.4690 (\textcolor{statsblue}{.0641}) \\

IL-NIQE 
& 0.6202 (\textcolor{statsblue}{.0883}) & 0.7171 (\textcolor{statsblue}{.0912}) & 0.6954 (\textcolor{statsblue}{.0896}) & 0.7215 (\textcolor{statsblue}{.0914})
& 0.6579 (\textcolor{statsblue}{.0705}) & 0.7413 (\textcolor{statsblue}{.0741}) & 0.7219 (\textcolor{statsblue}{.0719}) & 0.7477 (\textcolor{statsblue}{.0718})
& 0.4481 (\textcolor{statsblue}{.0747}) & 0.5401 (\textcolor{statsblue}{.0855}) & 0.5218 (\textcolor{statsblue}{.0842}) & 0.5432 (\textcolor{statsblue}{.0826}) \\

VIDEVAL 
& 0.6988 (\textcolor{statsblue}{.0694}) & \underline{0.8141 (\textcolor{statsblue}{.0564})} & 0.7759 (\textcolor{statsblue}{.0685}) & 0.7959 (\textcolor{statsblue}{.0563})
& 0.7238 (\textcolor{statsblue}{.0547}) & \underline{0.8316 (\textcolor{statsblue}{.0458})} & 0.7913 (\textcolor{statsblue}{.0638}) & 0.8071 (\textcolor{statsblue}{.0478})
& 0.5149 (\textcolor{statsblue}{.0596}) & \underline{0.6327 (\textcolor{statsblue}{.0599})} & 0.5979 (\textcolor{statsblue}{.0666}) & 0.6118 (\textcolor{statsblue}{.0574}) \\

RAPIQUE 
& 0.6804 (\textcolor{statsblue}{.0706}) & 0.7366 (\textcolor{statsblue}{.0688}) & 0.7254 (\textcolor{statsblue}{.0706}) & 0.7531 (\textcolor{statsblue}{.0672})
& 0.7045 (\textcolor{statsblue}{.0579}) & 0.7480 (\textcolor{statsblue}{.0559}) & 0.7417 (\textcolor{statsblue}{.0558}) & 0.7662 (\textcolor{statsblue}{.0522})
& 0.4986 (\textcolor{statsblue}{.0626}) & 0.5549 (\textcolor{statsblue}{.0639}) & 0.5418 (\textcolor{statsblue}{.0644}) & 0.5707 (\textcolor{statsblue}{.0633}) \\

\rowcolor{gray!15}
XGCAVNet 
& \multicolumn{4}{c}{\textbf{0.9511 (\textcolor{statsblue}{.0209})}}
& \multicolumn{4}{c}{\textbf{0.9552 (\textcolor{statsblue}{.0186})}}
& \multicolumn{4}{c}{\textbf{0.8177 (\textcolor{statsblue}{.0357})}} \\

\rowcolor{gray!15}
\textit{Improvement} 
& \multicolumn{4}{c}{\textcolor{red}{\textbf{+13.69\%}}}
& \multicolumn{4}{c}{\textcolor{red}{\textbf{+12.36\%}}}
& \multicolumn{4}{c}{\textcolor{red}{\textbf{+18.50\%}}} \\

\bottomrule

\end{tabular}
}
\end{table*}
\subsection{Two-Stage Optimization}
\label{subsec:two_stage_optimization}

XGCAVNet is optimized in two stages. In the first stage, we train the base model using only the offline CLIP and CLAP features:
\begin{equation}
    \hat{q}' =
    \mathcal{R}\left(\mathbf{F}_{v}^{0},\mathbf{F}_{a}^{0}\right),
\end{equation}
where $\mathcal{R}(\cdot)$ denotes the cross-modal quality regression module. $\mathbf{F}_{v}^{0}$ and $\mathbf{F}_{a}^{0}$ denote the visual features extracted from the frozen CLIP encoder and the audio features extracted from the frozen CLAP encoder without PRCM, respectively. This stage learns the visual projection, Transformer encoder, audio projection, and MLP regression head.

In the second stage, PRCM is inserted to calibrate the CLIP and CLAP features. The parameters learned in the first stage are loaded to initialize the base network, while PRCM is randomly initialized. The fine-tuning process is formulated as
\begin{equation}
    \hat{q}' =
    \mathcal{R}\left(\mathbf{F}_{v},\mathbf{F}_{a}\right),
\end{equation}
where $\mathbf{F}_{v}$ and $\mathbf{F}_{a}$ denote the PRCM-calibrated video and audio features. This two-stage strategy enables XGCAVNet to first learn a stable semantic quality mapping and then refine it with perceptual degradation residuals.

Let $q_i$ denote the MOS of the $i$-th sample. The loss function is defined as a combination of mean squared error loss and pairwise ranking loss:
\begin{equation}
    \mathcal{L}
    = \mathcal{L}_{\mathrm{mse}}
    + \lambda\mathcal{L}_{\mathrm{rank}},
\end{equation}
where
\begin{equation}
    \mathcal{L}_{\mathrm{mse}}
    = \frac{1}{N}\sum_{i=1}^{N}(\hat{q}_{i}-q_i)^2.
\end{equation}

For the ranking loss, only pairs with sufficiently different MOS values are used:
\begin{equation}
    \mathcal{P}=\{(i,j)\mid i<j,\ |q_i-q_j|>\tau\}.
\end{equation}

The pairwise ranking loss is defined as
\begin{equation}
    \mathcal{L}_{\mathrm{rank}}
    =
    \frac{1}{|\mathcal{P}|}\sum_{(i,j)\in\mathcal{P}}
    \max\left(0,\,
    m-\mathrm{sgn}(q_i-q_j)(\hat{q}_i-\hat{q}_j)\right),
\end{equation}
where $m$ is the ranking margin and $\tau$ is the threshold for filtering ambiguous pairs. In our implementation, $m=0.01$, $\tau=0.01$, and $\lambda=0.5$.

\section{Experiments}
\label{section6}
\subsection{Experimental Settings}
\subsubsection{Databases}
Comprehensive experiments are conducted on three AVQA databases, including our XGC-AVQA database, as well as the LIVE-SJTU\cite{livesjtu} and the UnB-AVQ\cite{unbavq} dataset. The database-size weighted average results (denoted as W.A.) are also provided to offer a comprehensive view of performance across the various databases.

\subsubsection{Evaluation Metrics}
We utilize three evaluation metrics, \textit{i.e.}, Pearson Linear Correlation Coefficient (PLCC), Spearman Rank Correlation Coefficient (SRCC), and the Kendall's Rank Correlation Coefficient (KRCC) to evaluate the correlation between the predicted scores and the ground-truth MOSs. Before computing these criteria, we apply a nonlinear mapping to the predicted scores via a five-parameter logistic regressor \cite{logic}:

\begin{equation}
    \hat{y} = \beta_1 \left( 0.5 - \frac{1}{1 + e^{\beta_2(y - \beta_3)}} \right) + \beta_4 y + \beta_5,
\end{equation}
where $\{\beta_i \mid i = 1, 2, \dots, 5\}$ are the regression coefficients determined during the fitting process. The variables $y$ and $\hat{y}$ correspond to the initial and mapped scores, respectively.




\begin{table*}[t]
\centering
\caption{Performance comparison of the Type II Deep Learning Benchmarks and our proposed XGCAVNet on the three AVQA databases. Mean and Std of the performance are reported. The best and second-best results are \textbf{bolded} and \underline{underlined}, respectively.}
\label{type2}
\small
\setlength{\tabcolsep}{4pt}

\resizebox{\textwidth}{!}{
\begin{tabular}{lcccccccccccc}
\toprule
Dataset & \multicolumn{12}{c}{XGC-AVQA} \\
\midrule
& \multicolumn{4}{c}{\textbf{SRCC}$\uparrow$ (\text{Std})} 
& \multicolumn{4}{c}{\textbf{PLCC}$\uparrow$ (\text{Std})} 
& \multicolumn{4}{c}{\textbf{KRCC}$\uparrow$ (\text{Std})} \\
\cmidrule(lr){2-5} \cmidrule(lr){6-9} \cmidrule(lr){10-13}
Model 
& VGGish & SoundNet & Cao \textit{et al.} & YamNET
& VGGish & SoundNet & Cao \textit{et al.} & YamNET
& VGGish & SoundNet & Cao \textit{et al.} & YamNET \\
\midrule

VSFA 
& 0.9072 (\textcolor{statsblue}{.0353}) & 0.8324 (\textcolor{statsblue}{.0330}) & 0.9095 (\textcolor{statsblue}{.0322}) & 0.8905 (\textcolor{statsblue}{.0357})
& 0.9117 (\textcolor{statsblue}{.0323}) & 0.8393 (\textcolor{statsblue}{.0325}) & 0.9138 (\textcolor{statsblue}{.0303}) & 0.8941 (\textcolor{statsblue}{.0332})
& 0.7451 (\textcolor{statsblue}{.0416}) & 0.6310 (\textcolor{statsblue}{.0308}) & 0.7491 (\textcolor{statsblue}{.0399}) & 0.7191 (\textcolor{statsblue}{.0420}) \\

FAST-VQA 
& 0.9054 (\textcolor{statsblue}{.0218}) & 0.8297 (\textcolor{statsblue}{.0208}) & 0.9097 (\textcolor{statsblue}{.0209}) & 0.8920 (\textcolor{statsblue}{.0246})
& 0.9092 (\textcolor{statsblue}{.0205}) & 0.8385 (\textcolor{statsblue}{.0207}) & 0.9150 (\textcolor{statsblue}{.0203}) & 0.8952 (\textcolor{statsblue}{.0237})
& 0.7343 (\textcolor{statsblue}{.0307}) & 0.6241 (\textcolor{statsblue}{.0220}) & 0.7422 (\textcolor{statsblue}{.0280}) & 0.7132 (\textcolor{statsblue}{.0316}) \\

FasterVQA 
& 0.8473 (\textcolor{statsblue}{.0289}) & 0.7958 (\textcolor{statsblue}{.0256}) & 0.8618 (\textcolor{statsblue}{.0292}) & 0.8267 (\textcolor{statsblue}{.0314})
& 0.8527 (\textcolor{statsblue}{.0280}) & 0.8035 (\textcolor{statsblue}{.0255}) & 0.8669 (\textcolor{statsblue}{.0279}) & 0.8325 (\textcolor{statsblue}{.0301})
& 0.6591 (\textcolor{statsblue}{.0336}) & 0.5865 (\textcolor{statsblue}{.0253}) & 0.6764 (\textcolor{statsblue}{.0357}) & 0.6336 (\textcolor{statsblue}{.0339}) \\

SimpleVQA 
& 0.8954 (\textcolor{statsblue}{.0272}) & 0.8157 (\textcolor{statsblue}{.0267}) & 0.8928 (\textcolor{statsblue}{.0331}) & 0.8866 (\textcolor{statsblue}{.0304})
& 0.9013 (\textcolor{statsblue}{.0248}) & 0.8274 (\textcolor{statsblue}{.0246}) & 0.8988 (\textcolor{statsblue}{.0316}) & 0.8932 (\textcolor{statsblue}{.0274})
& 0.7243 (\textcolor{statsblue}{.0372}) & 0.6131 (\textcolor{statsblue}{.0274}) & 0.7270 (\textcolor{statsblue}{.0439}) & 0.7122 (\textcolor{statsblue}{.0398}) \\

DOVER 
& \underline{0.9184 (\textcolor{statsblue}{.0194})} & 0.8355 (\textcolor{statsblue}{.0224}) & 0.9135 (\textcolor{statsblue}{.0213}) & 0.9084 (\textcolor{statsblue}{.0219})
& \underline{0.9226 (\textcolor{statsblue}{.0172})} & 0.8444 (\textcolor{statsblue}{.0209}) & 0.9192 (\textcolor{statsblue}{.0187}) & 0.9126 (\textcolor{statsblue}{.0196})
& \underline{0.7555 (\textcolor{statsblue}{.0282})} & 0.6327 (\textcolor{statsblue}{.0238}) & 0.7506 (\textcolor{statsblue}{.0306}) & 0.7393 (\textcolor{statsblue}{.0312}) \\

\rowcolor{gray!15}
XGCAVNet 
& \multicolumn{4}{c}{\textbf{0.9509 (\textcolor{statsblue}{.0189})}}
& \multicolumn{4}{c}{\textbf{0.9544 (\textcolor{statsblue}{.0169})}}
& \multicolumn{4}{c}{\textbf{0.8107 (\textcolor{statsblue}{.0327})}} \\

\rowcolor{gray!15}
\textit{Improvement} 
& \multicolumn{4}{c}{\textcolor{red}{\textbf{+3.25\%}}}
& \multicolumn{4}{c}{\textcolor{red}{\textbf{+3.18\%}}}
& \multicolumn{4}{c}{\textcolor{red}{\textbf{+5.53\%}}} \\

\midrule

Dataset & \multicolumn{12}{c}{LIVE-SJTU} \\
\midrule
& \multicolumn{4}{c}{\textbf{SRCC}$\uparrow$ (\text{Std})} 
& \multicolumn{4}{c}{\textbf{PLCC}$\uparrow$ (\text{Std})} 
& \multicolumn{4}{c}{\textbf{KRCC}$\uparrow$ (\text{Std})} \\
\cmidrule(lr){2-5} \cmidrule(lr){6-9} \cmidrule(lr){10-13}
Model 
& VGGish & SoundNet & Cao \textit{et al.} & YamNET
& VGGish & SoundNet & Cao \textit{et al.} & YamNET
& VGGish & SoundNet & Cao \textit{et al.} & YamNET \\
\midrule

VSFA 
& 0.9065 (\textcolor{statsblue}{.0399}) & 0.7084 (\textcolor{statsblue}{.0503}) & 0.9139 (\textcolor{statsblue}{.0315}) & 0.9167 (\textcolor{statsblue}{.0310})
& 0.9135 (\textcolor{statsblue}{.0394}) & 0.7073 (\textcolor{statsblue}{.0459}) & 0.9248 (\textcolor{statsblue}{.0337}) & 0.9315 (\textcolor{statsblue}{.0272})
& 0.7481 (\textcolor{statsblue}{.0551}) & 0.5271 (\textcolor{statsblue}{.0470}) & 0.7584 (\textcolor{statsblue}{.0499}) & 0.7610 (\textcolor{statsblue}{.0467}) \\

FAST-VQA 
& 0.9297 (\textcolor{statsblue}{.0299}) & 0.7243 (\textcolor{statsblue}{.0534}) & \underline{0.9444 (\textcolor{statsblue}{.0236})} & 0.9258 (\textcolor{statsblue}{.0297})
& 0.9378 (\textcolor{statsblue}{.0273}) & 0.7238 (\textcolor{statsblue}{.0466}) & \underline{0.9513 (\textcolor{statsblue}{.0216})} & 0.9358 (\textcolor{statsblue}{.0249})
& 0.7783 (\textcolor{statsblue}{.0487}) & 0.5404 (\textcolor{statsblue}{.0510}) & \underline{0.8061 (\textcolor{statsblue}{.0436})} & 0.7699 (\textcolor{statsblue}{.0478}) \\

FasterVQA 
& 0.8322 (\textcolor{statsblue}{.1200}) & 0.6459 (\textcolor{statsblue}{.1214}) & 0.8629 (\textcolor{statsblue}{.1016}) & 0.8403 (\textcolor{statsblue}{.1059})
& 0.8623 (\textcolor{statsblue}{.0882}) & 0.6554 (\textcolor{statsblue}{.0992}) & 0.8888 (\textcolor{statsblue}{.0819}) & 0.8667 (\textcolor{statsblue}{.0827})
& 0.6700 (\textcolor{statsblue}{.1115}) & 0.4763 (\textcolor{statsblue}{.0931}) & 0.7120 (\textcolor{statsblue}{.1087}) & 0.6738 (\textcolor{statsblue}{.1035}) \\

SimpleVQA 
& 0.9049 (\textcolor{statsblue}{.0401}) & 0.7047 (\textcolor{statsblue}{.0703}) & 0.9071 (\textcolor{statsblue}{.0362}) & 0.9033 (\textcolor{statsblue}{.0395})
& 0.9121 (\textcolor{statsblue}{.0426}) & 0.7028 (\textcolor{statsblue}{.0639}) & 0.9149 (\textcolor{statsblue}{.0416}) & 0.9151 (\textcolor{statsblue}{.0422})
& 0.7451 (\textcolor{statsblue}{.0550}) & 0.5263 (\textcolor{statsblue}{.0606}) & 0.7481 (\textcolor{statsblue}{.0533}) & 0.7413 (\textcolor{statsblue}{.0549}) \\

DOVER 
& 0.9256 (\textcolor{statsblue}{.0376}) & 0.7170 (\textcolor{statsblue}{.0555}) & 0.9365 (\textcolor{statsblue}{.0286}) & 0.9240 (\textcolor{statsblue}{.0321})
& 0.9303 (\textcolor{statsblue}{.0346}) & 0.7141 (\textcolor{statsblue}{.0503}) & 0.9413 (\textcolor{statsblue}{.0289}) & 0.9291 (\textcolor{statsblue}{.0299})
& 0.7741 (\textcolor{statsblue}{.0587}) & 0.5329 (\textcolor{statsblue}{.0517}) & 0.7930 (\textcolor{statsblue}{.0513}) & 0.7685 (\textcolor{statsblue}{.0514}) \\

\rowcolor{gray!15}
XGCAVNet 
& \multicolumn{4}{c}{\textbf{0.9641 (\textcolor{statsblue}{.0138})}}
& \multicolumn{4}{c}{\textbf{0.9684 (\textcolor{statsblue}{.0150})}}
& \multicolumn{4}{c}{\textbf{0.8459 (\textcolor{statsblue}{.0315})}} \\

\rowcolor{gray!15}
\textit{Improvement} 
& \multicolumn{4}{c}{\textcolor{red}{\textbf{+1.97\%}}}
& \multicolumn{4}{c}{\textcolor{red}{\textbf{+1.71\%}}}
& \multicolumn{4}{c}{\textcolor{red}{\textbf{+3.98\%}}} \\

\midrule

Dataset & \multicolumn{12}{c}{UnB-AVQ} \\
\midrule
& \multicolumn{4}{c}{\textbf{SRCC}$\uparrow$ (\text{Std})} 
& \multicolumn{4}{c}{\textbf{PLCC}$\uparrow$ (\text{Std})} 
& \multicolumn{4}{c}{\textbf{KRCC}$\uparrow$ (\text{Std})} \\
\cmidrule(lr){2-5} \cmidrule(lr){6-9} \cmidrule(lr){10-13}
Model 
& VGGish & SoundNet & Cao \textit{et al.} & YamNET
& VGGish & SoundNet & Cao \textit{et al.} & YamNET
& VGGish & SoundNet & Cao \textit{et al.} & YamNET \\
\midrule

VSFA 
& 0.5143 (\textcolor{statsblue}{.2707}) & 0.7979 (\textcolor{statsblue}{.0947}) & 0.6724 (\textcolor{statsblue}{.0886}) & 0.5846 (\textcolor{statsblue}{.2329})
& 0.6231 (\textcolor{statsblue}{.1846}) & 0.8579 (\textcolor{statsblue}{.0890}) & 0.6270 (\textcolor{statsblue}{.1076}) & 0.6020 (\textcolor{statsblue}{.1432})
& 0.4261 (\textcolor{statsblue}{.2117}) & 0.6255 (\textcolor{statsblue}{.1058}) & 0.5609 (\textcolor{statsblue}{.0860}) & 0.4927 (\textcolor{statsblue}{.1890}) \\

FAST-VQA 
& 0.7124 (\textcolor{statsblue}{.2851}) & 0.5334 (\textcolor{statsblue}{.3771}) & 0.8024 (\textcolor{statsblue}{.1271}) & 0.8324 (\textcolor{statsblue}{.1203})
& 0.8065 (\textcolor{statsblue}{.1755}) & 0.7642 (\textcolor{statsblue}{.1397}) & 0.8405 (\textcolor{statsblue}{.1097}) & 0.8655 (\textcolor{statsblue}{.1027})
& 0.5812 (\textcolor{statsblue}{.2517}) & 0.4155 (\textcolor{statsblue}{.2869}) & 0.6815 (\textcolor{statsblue}{.1379}) & 0.6918 (\textcolor{statsblue}{.1338}) \\

FasterVQA 
& 0.7190 (\textcolor{statsblue}{.2376}) & 0.7252 (\textcolor{statsblue}{.2365}) & 0.8253 (\textcolor{statsblue}{.1098}) & 0.8123 (\textcolor{statsblue}{.1388})
& 0.7990 (\textcolor{statsblue}{.1971}) & 0.8429 (\textcolor{statsblue}{.1517}) & 0.8700 (\textcolor{statsblue}{.0653}) & 0.8603 (\textcolor{statsblue}{.1134})
& 0.5697 (\textcolor{statsblue}{.2343}) & 0.5706 (\textcolor{statsblue}{.2356}) & 0.6991 (\textcolor{statsblue}{.1188}) & 0.6779 (\textcolor{statsblue}{.1641}) \\

SimpleVQA 
& 0.5181 (\textcolor{statsblue}{.2599}) & 0.8258 (\textcolor{statsblue}{.0831}) & 0.6802 (\textcolor{statsblue}{.0867}) & 0.6087 (\textcolor{statsblue}{.2128})
& 0.6224 (\textcolor{statsblue}{.1757}) & 0.8622 (\textcolor{statsblue}{.0905}) & 0.6060 (\textcolor{statsblue}{.1103}) & 0.6091 (\textcolor{statsblue}{.1640})
& 0.4370 (\textcolor{statsblue}{.2071}) & 0.6635 (\textcolor{statsblue}{.0933}) & 0.5748 (\textcolor{statsblue}{.0870}) & 0.5130 (\textcolor{statsblue}{.1819}) \\

DOVER 
& 0.7792 (\textcolor{statsblue}{.1485}) & 0.7594 (\textcolor{statsblue}{.1131}) & \underline{0.8450 (\textcolor{statsblue}{.1296})} & 0.8381 (\textcolor{statsblue}{.1194})
& 0.8334 (\textcolor{statsblue}{.1260}) & 0.8498 (\textcolor{statsblue}{.0965}) & \underline{0.8768 (\textcolor{statsblue}{.0844})} & 0.8752 (\textcolor{statsblue}{.0702})
& 0.6209 (\textcolor{statsblue}{.1535}) & 0.5997 (\textcolor{statsblue}{.0996}) & \underline{0.7112 (\textcolor{statsblue}{.1338})} & 0.7009 (\textcolor{statsblue}{.1266}) \\

\rowcolor{gray!15}
XGCAVNet 
& \multicolumn{4}{c}{\textbf{0.8923 (\textcolor{statsblue}{.0820})}}
& \multicolumn{4}{c}{\textbf{0.9048 (\textcolor{statsblue}{.0581})}}
& \multicolumn{4}{c}{\textbf{0.7849 (\textcolor{statsblue}{.0972})}} \\

\rowcolor{gray!15}
\textit{Improvement} 
& \multicolumn{4}{c}{\textcolor{red}{\textbf{+4.73\%}}}
& \multicolumn{4}{c}{\textcolor{red}{\textbf{+2.80\%}}}
& \multicolumn{4}{c}{\textcolor{red}{\textbf{+7.37\%}}} \\

\midrule

Dataset & \multicolumn{12}{c}{W.A.} \\
\midrule
& \multicolumn{4}{c}{\textbf{SRCC}$\uparrow$ (\text{Std})} 
& \multicolumn{4}{c}{\textbf{PLCC}$\uparrow$ (\text{Std})} 
& \multicolumn{4}{c}{\textbf{KRCC}$\uparrow$ (\text{Std})} \\
\cmidrule(lr){2-5} \cmidrule(lr){6-9} \cmidrule(lr){10-13}
Model 
& VGGish & SoundNet & Cao \textit{et al.} & YamNET
& VGGish & SoundNet & Cao \textit{et al.} & YamNET
& VGGish & SoundNet & Cao \textit{et al.} & YamNET \\
\midrule

VSFA 
& 0.8872 (\textcolor{statsblue}{.0482}) & 0.8015 (\textcolor{statsblue}{.0402}) & 0.8986 (\textcolor{statsblue}{.0349}) & 0.8812 (\textcolor{statsblue}{.0445})
& 0.8975 (\textcolor{statsblue}{.0417}) & 0.8092 (\textcolor{statsblue}{.0385}) & 0.9020 (\textcolor{statsblue}{.0350}) & 0.8882 (\textcolor{statsblue}{.0373})
& 0.7297 (\textcolor{statsblue}{.0533}) & 0.6063 (\textcolor{statsblue}{.0384}) & 0.7418 (\textcolor{statsblue}{.0446}) & 0.7175 (\textcolor{statsblue}{.0505}) \\

FAST-VQA 
& 0.9014 (\textcolor{statsblue}{.0370}) & 0.7899 (\textcolor{statsblue}{.0464}) & 0.9125 (\textcolor{statsblue}{.0269}) & 0.8969 (\textcolor{statsblue}{.0306})
& 0.9107 (\textcolor{statsblue}{.0299}) & 0.8078 (\textcolor{statsblue}{.0328}) & 0.9198 (\textcolor{statsblue}{.0251}) & 0.9032 (\textcolor{statsblue}{.0279})
& 0.7369 (\textcolor{statsblue}{.0461}) & 0.5939 (\textcolor{statsblue}{.0422}) & 0.7541 (\textcolor{statsblue}{.0372}) & 0.7255 (\textcolor{statsblue}{.0406}) \\

FasterVQA 
& 0.8373 (\textcolor{statsblue}{.0609}) & 0.7570 (\textcolor{statsblue}{.0587}) & 0.8602 (\textcolor{statsblue}{.0503}) & 0.8292 (\textcolor{statsblue}{.0543})
& 0.8523 (\textcolor{statsblue}{.0507}) & 0.7707 (\textcolor{statsblue}{.0492}) & 0.8722 (\textcolor{statsblue}{.0425}) & 0.8420 (\textcolor{statsblue}{.0467})
& 0.6571 (\textcolor{statsblue}{.0620}) & 0.5597 (\textcolor{statsblue}{.0519}) & 0.6859 (\textcolor{statsblue}{.0570}) & 0.6453 (\textcolor{statsblue}{.0569}) \\

SimpleVQA 
& 0.8786 (\textcolor{statsblue}{.0420}) & 0.7901 (\textcolor{statsblue}{.0398}) & 0.8855 (\textcolor{statsblue}{.0365}) & 0.8765 (\textcolor{statsblue}{.0417})
& 0.8898 (\textcolor{statsblue}{.0366}) & 0.7998 (\textcolor{statsblue}{.0371}) & 0.8878 (\textcolor{statsblue}{.0379}) & 0.8841 (\textcolor{statsblue}{.0378})
& 0.7147 (\textcolor{statsblue}{.0500}) & 0.5952 (\textcolor{statsblue}{.0386}) & 0.7243 (\textcolor{statsblue}{.0483}) & 0.7090 (\textcolor{statsblue}{.0505}) \\

DOVER 
& 0.9131 (\textcolor{statsblue}{.0302}) & 0.8038 (\textcolor{statsblue}{.0347}) & \underline{0.9155 (\textcolor{statsblue}{.0285})} & 0.9086 (\textcolor{statsblue}{.0292})
& 0.9199 (\textcolor{statsblue}{.0268}) & 0.8140 (\textcolor{statsblue}{.0316}) & \underline{0.9222 (\textcolor{statsblue}{.0244})} & 0.9146 (\textcolor{statsblue}{.0246})
& 0.7531 (\textcolor{statsblue}{.0417}) & 0.6076 (\textcolor{statsblue}{.0341}) & \underline{0.7586 (\textcolor{statsblue}{.0407})} & 0.7443 (\textcolor{statsblue}{.0408}) \\

\rowcolor{gray!15}
XGCAVNet 
& \multicolumn{4}{c}{\textbf{0.9511 (\textcolor{statsblue}{.0209})}}
& \multicolumn{4}{c}{\textbf{0.9552 (\textcolor{statsblue}{.0186})}}
& \multicolumn{4}{c}{\textbf{0.8177 (\textcolor{statsblue}{.0357})}} \\

\rowcolor{gray!15}
\textit{Improvement} 
& \multicolumn{4}{c}{\textcolor{red}{\textbf{+3.56\%}}}
& \multicolumn{4}{c}{\textcolor{red}{\textbf{+3.29\%}}}
& \multicolumn{4}{c}{\textcolor{red}{\textbf{+5.91\%}}} \\

\bottomrule

\end{tabular}
}
\end{table*}

\subsubsection{Implementation Details}
All experiments were conducted on an NVIDIA GeForce RTX 3090 GPU using PyTorch 2.5.1 with CUDA 12.1. For each database, the A/V sequences were randomly split into training and testing sets at an 80\%/20\% ratio. To avoid content leakage, distorted A/V sequences generated from the same reference sources were assigned to the same split.

To reduce performance bias, each benchmark method was independently evaluated over 100 random content-level splits. Considering the higher computational cost of XGCAVNet, we evaluated it on the first 10 of these 100 splits under the same evaluation protocol. The mean and standard deviation of all evaluation metrics were reported.

All trainable models were optimized using the Adam optimizer with an initial learning rate of $1\times10^{-4}$ and a batch size of 16. For XGCAVNet, we adopted a two-stage optimization strategy with the same initial learning rate. Visual features were extracted using a frozen CLIP ResNet50 image encoder, while audio features were extracted using a pretrained HTSAT-CLAP model. Both encoders were kept fixed during training, and only the downstream fusion and regression modules were optimized.
\subsection{Performance Analysis}

\subsubsection{Type I}
Table~\ref{type1} compares XGCAVNet with the Type I hand-crafted feature-based AVQA benchmark methods. It can be observed that XGCAVNet achieves the best performance on all three databases and on the weighted average results. On XGC-AVQA, XGCAVNet reaches 0.9509 SRCC, 0.9544 PLCC, and 0.8107 KRCC, outperforming the best hand-crafted baseline by 13.76\%, 12.77\%, and 18.28\%, respectively. Similar advantages are also observed on LIVE-SJTU and UnB-AVQ. Specifically, XGCAVNet obtains 0.9641 SRCC, 0.9684 PLCC, and 0.8459 KRCC on LIVE-SJTU, and 0.8923 SRCC, 0.9048 PLCC, and 0.7849 KRCC on UnB-AVQ. In terms of W.A. performance, XGCAVNet improves over the best hand-crafted baseline by 13.69\%, 12.36\%, and 18.50\% in SRCC, PLCC, and KRCC, respectively.

\begin{table*}[t]
\centering
\caption{Performance comparison of outstanding benchmark methods and our proposed XGCAVNet on different categories of XGC-AVQA subsets, including PGC, UGC, and AIGC. The best and second-best results are \textbf{bolded} and \underline{underlined}, respectively.}
\label{subset}
\small
\setlength{\tabcolsep}{4pt}

\resizebox{\textwidth}{!}{
\begin{tabular}{lcccccccccccc}
\toprule
Subset & \multicolumn{12}{c}{PGC} \\
\midrule
& \multicolumn{4}{c}{\textbf{SRCC}$\uparrow$ (\text{Std})} 
& \multicolumn{4}{c}{\textbf{PLCC}$\uparrow$ (\text{Std})} 
& \multicolumn{4}{c}{\textbf{KRCC}$\uparrow$ (\text{Std})} \\
\cmidrule(lr){2-5} \cmidrule(lr){6-9} \cmidrule(lr){10-13}
Model 
& VGGish & SoundNet & Cao \textit{et al.} & YamNET
& VGGish & SoundNet & Cao \textit{et al.} & YamNET
& VGGish & SoundNet & Cao \textit{et al.} & YamNET \\
\midrule

VSFA 
& 0.8676 (\textcolor{statsblue}{.0923}) & 0.7980 (\textcolor{statsblue}{.0900}) & 0.8824 (\textcolor{statsblue}{.0957}) & 0.8845 (\textcolor{statsblue}{.0899})
& 0.8828 (\textcolor{statsblue}{.0815}) & 0.8266 (\textcolor{statsblue}{.0565}) & 0.9039 (\textcolor{statsblue}{.0699}) & 0.8991 (\textcolor{statsblue}{.0734})
& 0.7146 (\textcolor{statsblue}{.0884}) & 0.6128 (\textcolor{statsblue}{.0708}) & 0.7403 (\textcolor{statsblue}{.0870}) & \underline{0.7430 (\textcolor{statsblue}{.0846})} \\

FAST-VQA 
& 0.8517 (\textcolor{statsblue}{.0621}) & 0.7954 (\textcolor{statsblue}{.0492}) & 0.8740 (\textcolor{statsblue}{.0489}) & 0.8532 (\textcolor{statsblue}{.0627})
& 0.8648 (\textcolor{statsblue}{.0578}) & 0.8113 (\textcolor{statsblue}{.0457}) & 0.8867 (\textcolor{statsblue}{.0455}) & 0.8647 (\textcolor{statsblue}{.0570})
& 0.6762 (\textcolor{statsblue}{.0747}) & 0.5957 (\textcolor{statsblue}{.0500}) & 0.7026 (\textcolor{statsblue}{.0594}) & 0.6769 (\textcolor{statsblue}{.0728}) \\

FasterVQA 
& 0.7806 (\textcolor{statsblue}{.0802}) & 0.7357 (\textcolor{statsblue}{.0667}) & 0.8145 (\textcolor{statsblue}{.0606}) & 0.7740 (\textcolor{statsblue}{.0910})
& 0.7989 (\textcolor{statsblue}{.0765}) & 0.7559 (\textcolor{statsblue}{.0626}) & 0.8300 (\textcolor{statsblue}{.0566}) & 0.7950 (\textcolor{statsblue}{.0794})
& 0.5988 (\textcolor{statsblue}{.0820}) & 0.5364 (\textcolor{statsblue}{.0637}) & 0.6290 (\textcolor{statsblue}{.0656}) & 0.5956 (\textcolor{statsblue}{.0930}) \\

SimpleVQA 
& 0.8741 (\textcolor{statsblue}{.0445}) & 0.8096 (\textcolor{statsblue}{.0392}) & \underline{0.8918 (\textcolor{statsblue}{.0499})} & 0.8795 (\textcolor{statsblue}{.0443})
& 0.8878 (\textcolor{statsblue}{.0404}) & 0.8288 (\textcolor{statsblue}{.0309}) & \underline{0.9041 (\textcolor{statsblue}{.0435})} & 0.8928 (\textcolor{statsblue}{.0380})
& 0.7051 (\textcolor{statsblue}{.0568}) & 0.6117 (\textcolor{statsblue}{.0404}) & 0.7288 (\textcolor{statsblue}{.0639}) & 0.7105 (\textcolor{statsblue}{.0578}) \\

DOVER 
& 0.8759 (\textcolor{statsblue}{.0570}) & 0.8035 (\textcolor{statsblue}{.0479}) & 0.8893 (\textcolor{statsblue}{.0543}) & 0.8821 (\textcolor{statsblue}{.0572})
& 0.8873 (\textcolor{statsblue}{.0534}) & 0.8188 (\textcolor{statsblue}{.0437}) & 0.8998 (\textcolor{statsblue}{.0493}) & 0.8908 (\textcolor{statsblue}{.0521})
& 0.7081 (\textcolor{statsblue}{.0724}) & 0.6055 (\textcolor{statsblue}{.0484}) & 0.7276 (\textcolor{statsblue}{.0688}) & 0.7158 (\textcolor{statsblue}{.0726}) \\

\rowcolor{gray!15}
XGCAVNet 
& \multicolumn{4}{c}{\textbf{0.9110 (\textcolor{statsblue}{.0425})}}
& \multicolumn{4}{c}{\textbf{0.9211 (\textcolor{statsblue}{.0393})}}
& \multicolumn{4}{c}{\textbf{0.7475 (\textcolor{statsblue}{.0594})}} \\

\rowcolor{gray!15}
\textit{Improvement} 
& \multicolumn{4}{c}{\textcolor{red}{\textbf{+1.93\%}}}
& \multicolumn{4}{c}{\textcolor{red}{\textbf{+1.71\%}}}
& \multicolumn{4}{c}{\textcolor{red}{\textbf{+0.45\%}}} \\

\midrule

Subset & \multicolumn{12}{c}{UGC} \\
\midrule
& \multicolumn{4}{c}{\textbf{SRCC}$\uparrow$ (\text{Std})} 
& \multicolumn{4}{c}{\textbf{PLCC}$\uparrow$ (\text{Std})} 
& \multicolumn{4}{c}{\textbf{KRCC}$\uparrow$ (\text{Std})} \\
\cmidrule(lr){2-5} \cmidrule(lr){6-9} \cmidrule(lr){10-13}
Model 
& VGGish & SoundNet & Cao \textit{et al.} & YamNET
& VGGish & SoundNet & Cao \textit{et al.} & YamNET
& VGGish & SoundNet & Cao \textit{et al.} & YamNET \\
\midrule

VSFA 
& 0.9013 (\textcolor{statsblue}{.0470}) & 0.8169 (\textcolor{statsblue}{.0537}) & 0.8990 (\textcolor{statsblue}{.0485}) & 0.8799 (\textcolor{statsblue}{.0558})
& 0.9086 (\textcolor{statsblue}{.0420}) & 0.8284 (\textcolor{statsblue}{.0410}) & 0.9087 (\textcolor{statsblue}{.0426}) & 0.8887 (\textcolor{statsblue}{.0505})
& 0.7423 (\textcolor{statsblue}{.0629}) & 0.6180 (\textcolor{statsblue}{.0489}) & 0.7385 (\textcolor{statsblue}{.0631}) & 0.7129 (\textcolor{statsblue}{.0670}) \\

FAST-VQA 
& 0.9058 (\textcolor{statsblue}{.0388}) & 0.8360 (\textcolor{statsblue}{.0344}) & \underline{0.9197 (\textcolor{statsblue}{.0286})} & 0.8908 (\textcolor{statsblue}{.0396})
& 0.9089 (\textcolor{statsblue}{.0360}) & 0.8446 (\textcolor{statsblue}{.0307}) & \underline{0.9237 (\textcolor{statsblue}{.0266})} & 0.8943 (\textcolor{statsblue}{.0377})
& 0.7390 (\textcolor{statsblue}{.0543}) & 0.6353 (\textcolor{statsblue}{.0388}) & \underline{0.7592 (\textcolor{statsblue}{.0446})} & 0.7165 (\textcolor{statsblue}{.0535}) \\

FasterVQA 
& 0.8405 (\textcolor{statsblue}{.0514}) & 0.7798 (\textcolor{statsblue}{.0498}) & 0.8660 (\textcolor{statsblue}{.0473}) & 0.8327 (\textcolor{statsblue}{.0479})
& 0.8526 (\textcolor{statsblue}{.0469}) & 0.7909 (\textcolor{statsblue}{.0479}) & 0.8770 (\textcolor{statsblue}{.0455}) & 0.8460 (\textcolor{statsblue}{.0433})
& 0.6573 (\textcolor{statsblue}{.0585}) & 0.5744 (\textcolor{statsblue}{.0475}) & 0.6891 (\textcolor{statsblue}{.0562}) & 0.6449 (\textcolor{statsblue}{.0532}) \\

SimpleVQA 
& 0.8417 (\textcolor{statsblue}{.0579}) & 0.7736 (\textcolor{statsblue}{.0547}) & 0.8538 (\textcolor{statsblue}{.0553}) & 0.8287 (\textcolor{statsblue}{.0580})
& 0.8539 (\textcolor{statsblue}{.0560}) & 0.7916 (\textcolor{statsblue}{.0525}) & 0.8681 (\textcolor{statsblue}{.0505}) & 0.8445 (\textcolor{statsblue}{.0508})
& 0.6677 (\textcolor{statsblue}{.0674}) & 0.5775 (\textcolor{statsblue}{.0519}) & 0.6854 (\textcolor{statsblue}{.0676}) & 0.6520 (\textcolor{statsblue}{.0649}) \\

DOVER 
& 0.9110 (\textcolor{statsblue}{.0360}) & 0.8277 (\textcolor{statsblue}{.0350}) & 0.9045 (\textcolor{statsblue}{.0328}) & 0.8943 (\textcolor{statsblue}{.0363})
& 0.9173 (\textcolor{statsblue}{.0327}) & 0.8387 (\textcolor{statsblue}{.0309}) & 0.9142 (\textcolor{statsblue}{.0291}) & 0.9014 (\textcolor{statsblue}{.0330})
& 0.7531 (\textcolor{statsblue}{.0537}) & 0.6295 (\textcolor{statsblue}{.0377}) & 0.7415 (\textcolor{statsblue}{.0479}) & 0.7261 (\textcolor{statsblue}{.0511}) \\

\rowcolor{gray!15}
XGCAVNet 
& \multicolumn{4}{c}{\textbf{0.9619 (\textcolor{statsblue}{.0069})}}
& \multicolumn{4}{c}{\textbf{0.9662 (\textcolor{statsblue}{.0058})}}
& \multicolumn{4}{c}{\textbf{0.8334 (\textcolor{statsblue}{.0128})}} \\

\rowcolor{gray!15}
\textit{Improvement} 
& \multicolumn{4}{c}{\textcolor{red}{\textbf{+4.22\%}}}
& \multicolumn{4}{c}{\textcolor{red}{\textbf{+4.25\%}}}
& \multicolumn{4}{c}{\textcolor{red}{\textbf{+7.42\%}}} \\

\midrule

Subset & \multicolumn{12}{c}{AIGC} \\
\midrule
& \multicolumn{4}{c}{\textbf{SRCC}$\uparrow$ (\text{Std})} 
& \multicolumn{4}{c}{\textbf{PLCC}$\uparrow$ (\text{Std})} 
& \multicolumn{4}{c}{\textbf{KRCC}$\uparrow$ (\text{Std})} \\
\cmidrule(lr){2-5} \cmidrule(lr){6-9} \cmidrule(lr){10-13}
Model 
& VGGish & SoundNet & Cao \textit{et al.} & YamNET
& VGGish & SoundNet & Cao \textit{et al.} & YamNET
& VGGish & SoundNet & Cao \textit{et al.} & YamNET \\
\midrule

VSFA 
& 0.8669 (\textcolor{statsblue}{.0748}) & 0.8303 (\textcolor{statsblue}{.0681}) & 0.8636 (\textcolor{statsblue}{.0845}) & 0.8621 (\textcolor{statsblue}{.0653})
& 0.8745 (\textcolor{statsblue}{.0697}) & 0.8464 (\textcolor{statsblue}{.0630}) & 0.8710 (\textcolor{statsblue}{.0829}) & 0.8691 (\textcolor{statsblue}{.0611})
& 0.6977 (\textcolor{statsblue}{.0841}) & 0.6384 (\textcolor{statsblue}{.0725}) & 0.6998 (\textcolor{statsblue}{.0953}) & 0.6870 (\textcolor{statsblue}{.0737}) \\

FAST-VQA 
& 0.8859 (\textcolor{statsblue}{.0479}) & 0.8446 (\textcolor{statsblue}{.0411}) & 0.8992 (\textcolor{statsblue}{.0414}) & 0.9083 (\textcolor{statsblue}{.0292})
& 0.8930 (\textcolor{statsblue}{.0438}) & 0.8594 (\textcolor{statsblue}{.0373}) & 0.9064 (\textcolor{statsblue}{.0374}) & 0.9136 (\textcolor{statsblue}{.0258})
& 0.7163 (\textcolor{statsblue}{.0659}) & 0.6477 (\textcolor{statsblue}{.0487}) & 0.7375 (\textcolor{statsblue}{.0604}) & 0.7428 (\textcolor{statsblue}{.0425}) \\

FasterVQA 
& 0.8758 (\textcolor{statsblue}{.0486}) & 0.8453 (\textcolor{statsblue}{.0381}) & 0.8682 (\textcolor{statsblue}{.0520}) & 0.8707 (\textcolor{statsblue}{.0411})
& 0.8845 (\textcolor{statsblue}{.0459}) & 0.8584 (\textcolor{statsblue}{.0368}) & 0.8757 (\textcolor{statsblue}{.0499}) & 0.8793 (\textcolor{statsblue}{.0401})
& 0.7042 (\textcolor{statsblue}{.0628}) & 0.6518 (\textcolor{statsblue}{.0456}) & 0.6964 (\textcolor{statsblue}{.0631}) & 0.6969 (\textcolor{statsblue}{.0541}) \\

SimpleVQA 
& 0.8636 (\textcolor{statsblue}{.0675}) & 0.8225 (\textcolor{statsblue}{.0599}) & 0.8365 (\textcolor{statsblue}{.0755}) & 0.8807 (\textcolor{statsblue}{.0496})
& 0.8756 (\textcolor{statsblue}{.0586}) & 0.8428 (\textcolor{statsblue}{.0478}) & 0.8505 (\textcolor{statsblue}{.0654}) & 0.8917 (\textcolor{statsblue}{.0413})
& 0.6943 (\textcolor{statsblue}{.0826}) & 0.6308 (\textcolor{statsblue}{.0641}) & 0.6665 (\textcolor{statsblue}{.0840}) & 0.7106 (\textcolor{statsblue}{.0638}) \\

DOVER 
& 0.9027 (\textcolor{statsblue}{.0452}) & 0.8537 (\textcolor{statsblue}{.0390}) & 0.9004 (\textcolor{statsblue}{.0416}) & \underline{0.9138 (\textcolor{statsblue}{.0321})}
& 0.9086 (\textcolor{statsblue}{.0428}) & 0.8670 (\textcolor{statsblue}{.0348}) & 0.9074 (\textcolor{statsblue}{.0379}) & \underline{0.9194 (\textcolor{statsblue}{.0285})}
& 0.7446 (\textcolor{statsblue}{.0642}) & 0.6600 (\textcolor{statsblue}{.0439}) & 0.7400 (\textcolor{statsblue}{.0569}) & \underline{0.7550 (\textcolor{statsblue}{.0482})} \\

\rowcolor{gray!15}
XGCAVNet 
& \multicolumn{4}{c}{\textbf{0.9400 (\textcolor{statsblue}{.0342})}}
& \multicolumn{4}{c}{\textbf{0.9447 (\textcolor{statsblue}{.0321})}}
& \multicolumn{4}{c}{\textbf{0.8024 (\textcolor{statsblue}{.0586})}} \\

\rowcolor{gray!15}
\textit{Improvement} 
& \multicolumn{4}{c}{\textcolor{red}{\textbf{+2.62\%}}}
& \multicolumn{4}{c}{\textcolor{red}{\textbf{+2.53\%}}}
& \multicolumn{4}{c}{\textcolor{red}{\textbf{+4.74\%}}} \\

\bottomrule

\end{tabular}
}
\end{table*}

Several observations can be drawn from the Type I comparisons. First, incorporating audio features generally improves the performance over the w/o AF setting, indicating that audio information is important for audio-visual quality prediction. Second, among hand-crafted visual models, VIDEVAL and TLVQM usually perform better than image-level models such as NIQE and BRISQUE, since they are able to capture more temporal quality-related information. Third, despite these improvements, hand-crafted features remain limited when dealing with diverse audio-visual contents and mixed distortions.


\subsubsection{Type II}
Table~\ref{type2} compares XGCAVNet with Type II deep learning-based AVQA baselines. Compared with Type I hand-crafted methods, Type II approaches generally achieve superior performance, demonstrating the effectiveness of deep visual and audio representations for audio-visual quality prediction. Nevertheless, XGCAVNet consistently outperforms all Type II baselines across the three databases as well as in terms of the W.A. results. On XGC-AVQA, XGCAVNet improves upon the best-performing baseline by 3.25\%, 3.18\%, and 5.53\% in terms of SRCC, PLCC, and KRCC, respectively. Moreover, for the weighted average results, XGCAVNet also surpasses the best deep baseline by 3.56\%, 3.29\%, and 5.91\% on the three metrics, respectively.

Several observations can be made from the Type II benchmark results. First, the choice of visual feature extractor has a clear impact on AVQA performance. Among the compared visual models, DOVER and FAST-VQA usually achieve better results than VSFA, SimpleVQA, and FasterVQA, suggesting that stronger video quality representations are beneficial for audio-visual quality prediction. Second, the audio feature extractor also plays an important role. The audio model of Cao \textit{et al.} generally provides competitive and stable performance, especially when combined with FAST-VQA or DOVER. In contrast, SoundNet performs relatively weakly on XGC-AVQA and LIVE-SJTU, but shows better results on UnB-AVQ for some visual backbones, indicating that different audio representations may be sensitive to database-specific distortion distributions. Third, although Type II methods significantly improve over Type I methods, directly combining existing VQA and AQA deep features is still insufficient to fully model audio-visual perceptual quality. The consistent superiority of XGCAVNet demonstrates that the CLIP and CLAP semantic representations and the degradation-aware residual calibration strategy can learn more robust audio-visual quality-aware features across different databases.

\subsection{Performance on XGC-AVQA Subsets}

To further analyze the robustness of XGCAVNet under different content sources, we evaluate the model on three subsets of XGC-AVQA, including PGC, UGC, and AIGC. The results are summarized in Table~\ref{subset}. XGCAVNet achieves consistently strong performance across all subsets.
On the PGC subset, the proposed method achieves 0.9110 SRCC, 0.9211 PLCC, and 0.7475 KRCC, outperforming all baselines. On the UGC subset, XGCAVNet achieves the best performance among all methods, with SRCC and PLCC both exceeding 0.95, demonstrating strong robustness in real-world scenarios. On the AIGC subset, the model also maintains competitive performance, indicating that it generalizes well to AI-generated content with semantic distortions.

Overall, the results show that XGCAVNet performs consistently across different content sources, benefiting from the proposed semantic and residual-enhanced representation learning strategy.

\subsection{Cross-Database Evaluation}

\begin{table*}[htbp]
\centering
\caption{\textsc{Cross-database evaluation results obtained by training on XGC-AVQA and testing on LIVE-SJTU and UnB-AVQ. The best and second-best results are marked in \textbf{boldface} and \underline{underline}, respectively.}}
\label{tab:crossdataset}
\resizebox{0.85\textwidth}{!}{
\begin{tabular}{l|ccc|ccc}
\toprule
Training & \multicolumn{6}{c}{XGC-AVQA} \\ \hline
Testing & \multicolumn{3}{c|}{LIVE-SJTU} & \multicolumn{3}{c}{UnB-AVQ} \\ \hline
Criteria & \multicolumn{1}{c}{\textbf{SRCC}$\uparrow$} & \multicolumn{1}{c}{\textbf{PLCC}$\uparrow$} & \multicolumn{1}{c|}{\textbf{KRCC}$\uparrow$} & \multicolumn{1}{c}{\textbf{SRCC}$\uparrow$} & \multicolumn{1}{c}{\textbf{PLCC}$\uparrow$} & \multicolumn{1}{c}{\textbf{KRCC}$\uparrow$} \\
\hline

VIDEVAL + RASTA-PLP & 0.6312 & 0.6241 & 0.4486 & 0.3804 & 0.4114 & 0.2670 \\

BLIINDS + MFCC & 0.7700 & 0.7745 & 0.5672 & 0.6182 & 0.6447 & 0.4432 \\

BLIINDS + LPCC & 0.5728 & 0.5907 & 0.3965 & 0.5113 & 0.5469 & 0.3540 \\

TLVQM + RASTA-PLP & 0.5436 & 0.5502 & 0.3797 & 0.5299 & 0.5509 & 0.3947 \\

SimpleVQA + SoundNet & 0.7144 & 0.7011 & 0.5315 & \underline{0.7522} & \underline{0.7330} & \underline{0.5474} \\
FAST-VQA + Cao \textit{et al.} & 0.8417 & 0.8217 & 0.6546 & 0.6779 & 0.6584 & 0.4980 \\

DOVER + Cao \textit{et al.} & 0.8399 & 0.8278 & 0.6552 & 0.7048 & 0.6897 & 0.5059 \\

DOVER + VGGish & \underline{0.8563} & \underline{0.8356} & \underline{0.6725} & 0.6816 & 0.6600 & 0.4816 \\

\rowcolor{gray!15}
XGCAVNet & \textbf{0.8598} & \textbf{0.8690} & \textbf{0.6774} & \textbf{0.8038} & \textbf{0.8158} & \textbf{0.6179} \\

\rowcolor{gray!15}
\textit{Improvement} & \textcolor{red}{\textbf{+0.35\%}} & \textcolor{red}{\textbf{+3.34\%}} & \textcolor{red}{\textbf{+0.49\%}} & \textcolor{red}{\textbf{+5.16\%}} & \textcolor{red}{\textbf{+8.28\%}} & \textcolor{red}{\textbf{+7.05\%}} \\

\bottomrule
\end{tabular}
}
\end{table*}

To evaluate the generalization ability of XGCAVNet under unseen database distributions, we conduct cross-database evaluation by training on XGC-AVQA and testing on LIVE-SJTU and UnB-AVQ. As shown in Table~\ref{tab:crossdataset}, XGCAVNet achieves the best performance among the listed methods on both target databases. On LIVE-SJTU, it obtains 0.8598 SRCC, 0.8690 PLCC, and 0.6774 KRCC, outperforming the best competing method by 0.35\%, 3.34\%, and 0.49\%, respectively. On UnB-AVQ, it achieves 0.8038 SRCC, 0.8158 PLCC, and 0.6179 KRCC, with gains of 5.16\%, 8.28\%, and 7.05\%, respectively.

These cross-database results indicate that XGC-AVQA provides diverse training samples that are beneficial for learning transferable audio-visual quality representations. Compared with these AVQA baselines, XGCAVNet learns more transferable audio-visual quality representations from XGC-AVQA and shows stronger cross-database robustness.

\subsection{Ablation Study}
\begin{table*}[t]
\centering
\caption{Ablation study of the proposed XGCAVNet. The best values within each ablation group are marked in \textbf{boldface}.}
\label{tab:ablation_study}
\small
\setlength{\tabcolsep}{6pt}

\resizebox{\textwidth}{!}{
\begin{tabular}{c|c|ccc|ccc|ccc|ccc}
\toprule
& Database 
& \multicolumn{3}{c|}{XGC-AVQA} 
& \multicolumn{3}{c|}{LIVE-SJTU} 
& \multicolumn{3}{c|}{UnB-AVQ} 
& \multicolumn{3}{c}{W. A.} \\
\cline{2-14}
& Criteria 
& \textbf{SRCC}$\uparrow$ & \textbf{PLCC}$\uparrow$ & \textbf{KRCC}$\uparrow$
& \textbf{SRCC}$\uparrow$ & \textbf{PLCC}$\uparrow$ & \textbf{KRCC}$\uparrow$
& \textbf{SRCC}$\uparrow$ & \textbf{PLCC}$\uparrow$ & \textbf{KRCC}$\uparrow$
& \textbf{SRCC}$\uparrow$ & \textbf{PLCC}$\uparrow$ & \textbf{KRCC}$\uparrow$ \\
\hline

\multirow{4}{*}{\begin{tabular}{c}Video\\Feature\end{tabular}}
& \textit{w/o} VF 
& 0.3796 & 0.4073 & 0.2661 & 0.5340 & 0.5919 & 0.3946 & 0.3814 & 0.4326 & 0.3269 & 0.4160 & 0.4520 & 0.2994 \\
& $\mathrm{VF}_{ImageNet}$ 
& 0.9426 & 0.9455 & 0.7978 & 0.9623 & 0.9655 & 0.8440 & \textbf{0.9245} & \textbf{0.9346} & \textbf{0.8212} & 0.9463 & 0.9497 & 0.8099 \\
& $\mathrm{VF}_{preIQA}$ 
& 0.9206 & 0.9242 & 0.7575 & 0.9486 & 0.9567 & 0.8217 & 0.8532 & 0.8677 & 0.7576 & 0.9238 & 0.9290 & 0.7726 \\
& Proposed 
& \textbf{0.9509} & \textbf{0.9544} & \textbf{0.8107} & \textbf{0.9641} & \textbf{0.9684} & \textbf{0.8459} & 0.8923 & 0.9048 & 0.7849 & \textbf{0.9511} & \textbf{0.9552} & \textbf{0.8177} \\
\hline

\multirow{4}{*}{\begin{tabular}{c}Audio\\Feature\end{tabular}}
& \textit{w/o} AF 
& 0.8611 & 0.8668 & 0.6607 & 0.7484 & 0.7464 & 0.5732 & 0.8643 & 0.8680 & 0.7061 & 0.8348 & 0.8385 & 0.6424 \\
& $\mathrm{AF}_{MFCC}$ 
& 0.9305 & 0.9323 & 0.7722 & 0.9463 & 0.9502 & 0.8126 & 0.8440 & 0.8713 & 0.7243 & 0.9298 & 0.9334 & 0.7793 \\
& $\mathrm{AF}_{LPCC}$ 
& 0.9469 & 0.9512 & 0.8007 & 0.9549 & 0.9648 & 0.8275 & 0.7343 & 0.8118 & 0.6243 & 0.9380 & 0.9474 & 0.7981 \\
& Proposed 
& \textbf{0.9509} & \textbf{0.9544} & \textbf{0.8107} & \textbf{0.9641} & \textbf{0.9684} & \textbf{0.8459} & \textbf{0.8923} & \textbf{0.9048} & \textbf{0.7849} & \textbf{0.9511} & \textbf{0.9552} & \textbf{0.8177} \\
\hline

\multirow{2}{*}{Fusion}
& $\mathrm{FC}_{separate}$ 
& 0.9312 & 0.9340 & 0.7730 & 0.9033 & 0.9060 & 0.7411 & 0.6853 & 0.8321 & 0.5728 & 0.9122 & 0.9223 & 0.7554 \\
& Proposed 
& \textbf{0.9509} & \textbf{0.9544} & \textbf{0.8107} & \textbf{0.9641} & \textbf{0.9684} & \textbf{0.8459} & \textbf{0.8923} & \textbf{0.9048} & \textbf{0.7849} & \textbf{0.9511} & \textbf{0.9552} & \textbf{0.8177} \\
\hline

\multirow{2}{*}{\begin{tabular}{c}Residual\\Calibration\end{tabular}}
& w/o PRCM
& 0.9436 & 0.9467 & 0.7942 & 0.9515 & 0.9575 & 0.8164 & 0.8622 & 0.8710 & 0.7546 & 0.9413 & 0.9454 & 0.7974 \\
& Proposed 
& \textbf{0.9509} & \textbf{0.9544} & \textbf{0.8107} & \textbf{0.9641} & \textbf{0.9684} & \textbf{0.8459} & \textbf{0.8923} & \textbf{0.9048} & \textbf{0.7849} & \textbf{0.9511} & \textbf{0.9552} & \textbf{0.8177} \\

\bottomrule
\end{tabular}
}
\end{table*}

Table~\ref{tab:ablation_study} presents the ablation results of XGCAVNet, where all results are averaged over ten repeated experiments. We investigate the effects of the visual feature extractor, audio feature extractor, fusion strategy, and residual calibration module.

For the visual feature ablation, removing the visual branch (\textit{w/o} VF) causes a significant performance drop, confirming the dominant role of visual information in AVQA. We also evaluate different visual backbones by replacing the CLIP image encoder with ResNet-50 pretrained on ImageNet ($\mathrm{VF}_{ImageNet}$)\cite{resnet}, and ResNet-50 pretrained by Li \textit{et al.} \cite{preiqa} on four IQA databases ($\mathrm{VF}_{preIQA}$), including BID\cite{bid}, LIVE Challenge\cite{live}, KonIQ-10k\cite{koniq}, and SPAQ\cite{spaq}. Compared with these ResNet-50-based variants, the proposed CLIP-based visual encoder achieves better overall performance, indicating that semantic-aware visual representations are more effective for modeling diverse audio-visual quality distortions.

For the audio feature ablation, removing the audio branch (\textit{w/o} AF) also degrades the prediction performance. Meanwhile, replacing CLAP with MFCC ($\mathrm{AF}_{MFCC}$) or LPCC ($\mathrm{AF}_{LPCC}$) leads to inferior results, suggesting that the audio representations extracted by CLAP with semantic information are more discriminative than conventional hand-crafted acoustic features for AVQA.

For the fusion ablation, the proposed nonlinear fusion head consistently outperforms the single fully connected layer ($\mathrm{FC}_{separate}$), demonstrating that the MLP-based regression module can better model the complex interactions between visual and audio quality representations.

Finally, removing PRCM (\textit{w/o} PRCM) leads to consistent performance degradation, which verifies the effectiveness of perceptual residual calibration. This demonstrates that PRCM can complement pretrained CLIP and CLAP features with fine-grained distortion-aware cues. Overall, these ablation results validate the necessity and effectiveness of each key component in XGCAVNet.

\subsection{Efficiency Analysis}
Compared with existing AVQA baselines, XGCAVNet achieves competitive parameter efficiency with 70.264M total parameters, reducing the parameter scale by 4.69\%, 46.20\%, 34.47\%, and 30.92\% compared with DOVER+SoundNet (73.722M), DOVER+VGGish (130.592M), SimpleVQA+VGGish (107.222M), and FAST-VQA+VGGish (101.716M), respectively. During training, only 4.398M parameters are fine-tuned, accounting for 6.26\% of the total, indicating that XGCAVNet effectively adapts pre-trained CLIP and CLAP representations to AVQA with limited trainable parameters, achieving a favorable balance between prediction accuracy and parameter efficiency.

\section{Conclusion}
\label{section7}
In this paper, we presented XGC-AVQA, a mixed-source no-reference audio-visual quality assessment dataset covering professionally generated, user-generated, and AI-generated contents. The dataset contains 85 source audio-visual sequences and 1,020 distorted samples with audio, video, and overall subjective quality annotations. Through questionnaire studies, MOS analysis and A/V component analysis, we show that XGC-AVQA provides diverse quality levels and exhibits a clear visual-dominance effect in audio-visual perception. Based on this dataset, we establish comprehensive AVQA benchmarks using both hand-crafted and deep-learning-based methods, and propose XGCAVNet, a semantic-prior-based AVQA framework built upon pre-trained CLIP and CLAP models. By introducing a perceptual residual calibration module and a two-stage optimization strategy, XGCAVNet effectively integrates semantic representations with distortion-aware cues. Extensive experiments on XGC-AVQA, LIVE-SJTU, and UnB-AVQ demonstrate consistent superiority and strong cross-dataset generalization. Ablation studies further validate the effectiveness of each key component.

\bibliographystyle{IEEEtran}
\bibliography{refs}

\vspace{11pt}

\vfill

\end{document}